\documentclass[10pt,twocolumn,letterpaper]{article}

\usepackage[pagenumbers]{cvpr}      %

\usepackage{cuted} %

\usepackage{currfile} %

\usepackage{caption} %
\usepackage{float}
\usepackage{algorithm}
\usepackage{algorithmic}

\definecolor{red}{rgb}{0,0,0}

\makeatletter
\newcommand{\relatedparagraph}{\@startsection{paragraph}{4}{\z@}%
  {6pt}{-1em}{\normalfont\normalsize\bfseries}}
\makeatother

\usepackage{needspace}

\definecolor{revisionblue}{RGB}{0,0,0}
\newcommand{\cosmosrevision}[1]{{\color{revisionblue}#1}}

\definecolor{currentrevisionred}{RGB}{0,0,0}
\newcommand{\currentrevision}[1]{{\color{currentrevisionred}#1}}

\definecolor{s2emphasisred}{RGB}{0,0,0}

\definecolor{red}{RGB}{0,0,0}

\definecolor{cvprblue}{rgb}{0.21,0.49,0.74}
\usepackage[
    hypertexnames=false,
    breaklinks,
    colorlinks,
    allcolors=black
]{hyperref}
\def\confName{CVPR}
\def\confYear{2027}

\title{When to Observe Again: Adaptive Execution Horizons for World Action Models}

\author{
Xinyu Shao \qquad Xiu Li\\
Tsinghua Shenzhen International Graduate School, Tsinghua University%

}

\hypersetup{pdfauthor={Xinyu Shao, Xiu Li},pdftitle={When to Observe Again: Adaptive Execution Horizons for World Action Models}}
\begin{document}

\maketitle

\begin{abstract}
World Action Models (WAMs) jointly generate robot actions and imagined visual futures. Each generated chunk leaves one decision open: when should the robot observe again? Our analysis of Motus reveals that mean per-token attention density decreases for observed visual tokens and increases for imagined-future tokens along a chunk. The log-ratio of these densities varies across planning decisions, even at the same action position. We introduce \textbf{WM-Horizon} (WMH), a training-free method that uses this relative attention sequence to adapt each chunk's execution horizon, reusing policy attention already available at inference time. We evaluate WMH using Motus on RoboTwin and Cosmos-Policy on RoboCasa, alongside three real robot manipulation tasks using a shared Motus policy. Compared with Fixed-16, WMH increases success from 80.53\% to 89.22\% on RoboTwin and from 67.50\% to 75.25\% on RoboCasa, where it also reduces policy invocations by 29.5\%. In real robot experiments, WMH succeeds in 51 of 60 trials, compared with 37 for Fixed-16. Together, these results demonstrate that relative attention provides a signal for selecting when a robot should stop executing and observe again.
\end{abstract}

\suppressfloats[t] %
\begin{figure}[t]
\centering
\includegraphics[width=0.86\linewidth]{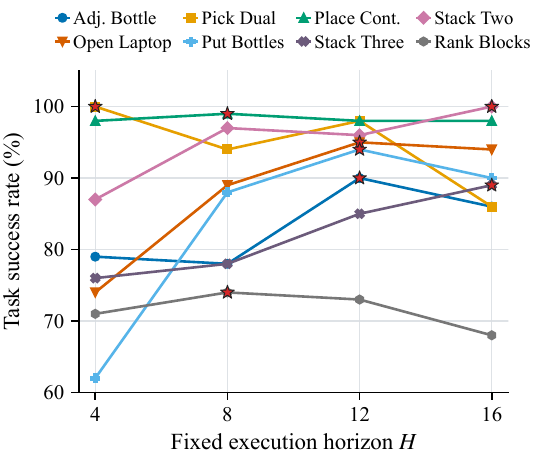}
\caption{Effect of the execution horizon on task success in RoboTwin.
Each curve represents one of eight selected tasks evaluated at
$H\in\{4,8,12,16\}$. Red stars mark all tested horizons at which
each task achieves its maximum success rate (SR).}
\label{fig:teaser}
\end{figure}

\section{Introduction}
\label{sec:intro}

\textcolor{red}{World Action Models (WAMs) jointly generate robot actions and imagined visual futures from the current observation and task instruction~\cite{shen2025videovla,ye2026dreamzero,bi2025motus}. Yet generating a visual future leaves an execution decision open: how long should the robot act before observing again? At execution time, the robot performs a prefix of its generated action chunk before obtaining a new observation and replanning~\cite{zhao2023act,chi2023diffusionpolicy,black2024pi0}. The prediction horizon specifies how many actions the model generates, whereas the execution horizon determines how many it performs before observing.}

\textcolor{red}{Longer execution horizons reduce policy invocations and chunk transitions but delay the next visual observation. Shorter horizons enable more timely responses to scene changes at the cost of more frequent replanning. Figure~\ref{fig:teaser} shows that the best tested fixed horizon varies across eight selected RoboTwin tasks, making a single fixed horizon a compromise. The appropriate execution horizon can also vary within a task as manipulation progresses from approach to contact and fine adjustment. This motivates our central question: given a generated action chunk, when should the robot stop executing and observe again?}

\textcolor{red}{In WAMs that expose action-to-visual attention, joint visual and action generation connects action queries to two distinct visual sources. Observed visual tokens encode evidence from the current scene, whereas imagined future visual tokens encode a predicted continuation generated by the model. This structure raises a question about action generation itself: how do action queries attend to these two visual sources along a generated action chunk, and how does their relative attention vary across planning decisions? Comparing mean per-token attention densities allows us to examine these interactions. We further study whether this information can guide execution horizon selection, complementing adaptive execution methods based on action variability and attention signals~\cite{liang2026adaptive,wang2026autohorizon,xu2026knowingwhen}.}

\textcolor{red}{We characterize these interactions in Motus (Fig.~\ref{fig:mechanism}). Across 437 planning anchors, mean per-token attention density to observed visual tokens decreases along the action chunk, while density to imagined future tokens increases. The log-ratio of these densities varies across planning decisions, even at the same action position.}

\textcolor{red}{Building on this structure, we introduce WM-Horizon (WMH), a training-free method that selects execution horizons from the current chunk's relative-attention sequence. WMH reuses attention already produced during WAM inference and executes the selected prefix without modifying generated actions. It keeps the backbone frozen and requires neither auxiliary predictors nor additional candidate rollouts. Backbone-specific attention extraction and prefix selection accommodate different WAM representations.}

\textcolor{red}{We evaluate WMH in closed-loop simulation using Motus on RoboTwin and Cosmos-Policy on RoboCasa, and on three real-world manipulation tasks using a shared Motus policy. We evaluate both task success and policy invocation frequency. At nearly identical mean executed horizons, WMH achieves higher success and fewer policy invocations than Fixed-12 on seven RoboTwin tasks (Table~\ref{tab:efficiency}). Attention-source ablations assess the value of comparing observed and imagined visual tokens, while a task-wise Matched Random control tests whether conditioning horizon selection on the current chunk's relative-attention sequence adds value beyond reproducing a task-specific horizon distribution.}

Our contributions are threefold:
\begin{itemize}
    \item \textcolor{red}{We characterize how action queries in Motus attend to observed and imagined-future visual tokens. Along action chunks, mean per-token attention density decreases for observed tokens and increases for imagined tokens, while their log-ratio varies across planning decisions.}
    \item \textcolor{red}{We propose WM-Horizon, a training-free method that uses the relative-attention sequence of observed and imagined visual tokens to adapt execution horizons. It requires no additional training or auxiliary predictors and preserves generated actions.}
    \item \textcolor{red}{We validate WM-Horizon across two WAM backbones, simulation benchmarks, and real-world manipulation, demonstrating improved task success and a favorable trade-off between task performance and policy invocation frequency. Attention-source ablations and a Matched Random control further support the utility of relative attention for adaptive execution.}
\end{itemize}

\begin{figure*}[t]
\centering
\includegraphics[width=\textwidth]{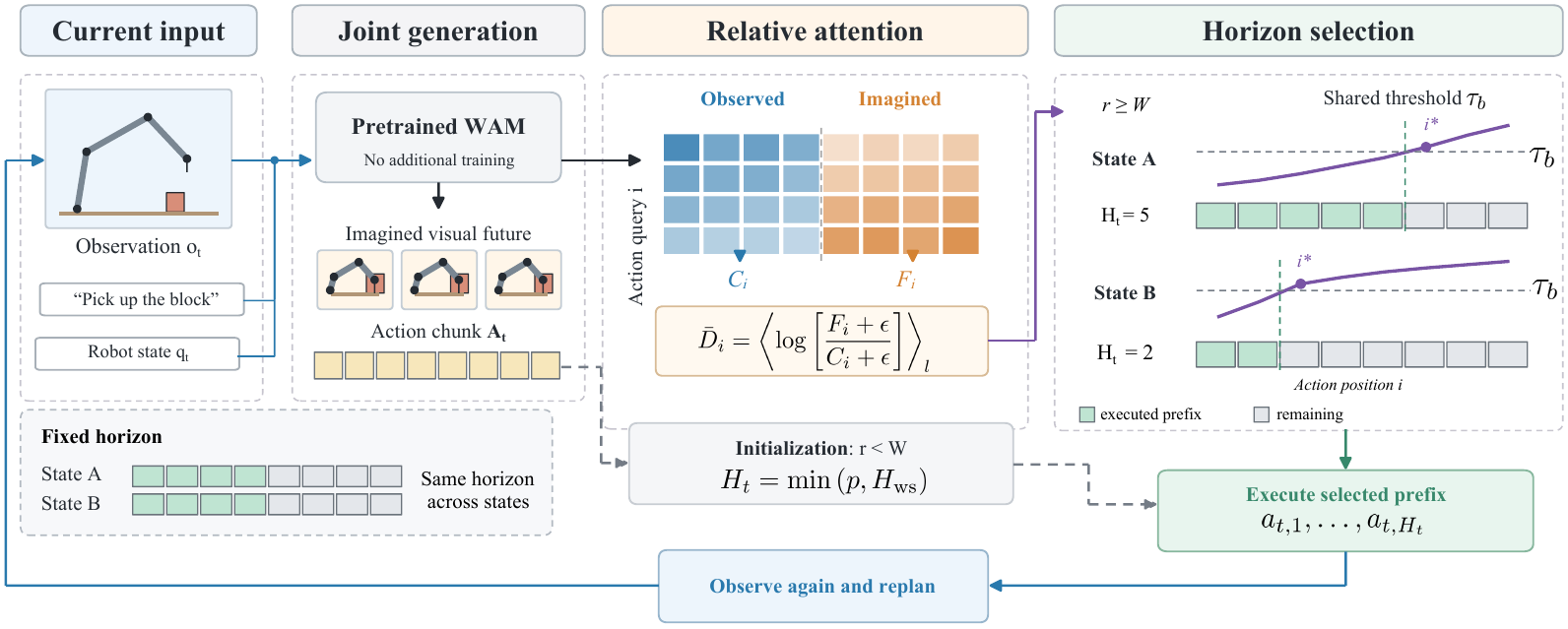}
\caption{WM-Horizon overview. A WAM jointly generates actions and imagined visual futures. $C_i,F_i$ denote observed-token and imagined-token mean per-token attention densities. Their layer-averaged log-ratio $\bar D_i$ forms the relative-attention sequence. After RHI, Motus uses $H_t=\max\{H_{\min},i^\star-1\}$ for crossing $i^\star$ (Eq.~\ref{eq:relative_horizon}). Cosmos-Policy uses soft prefix selection.}
\label{fig:framework}
\end{figure*}

\section{Related Work}
\label{sec:related}

\relatedparagraph{Adaptive Execution Horizons.}
\textcolor{red}{Action chunking predicts coherent action sequences~\cite{zhao2023act,chi2023diffusionpolicy}, while adaptive execution selects how much to execute before replanning. Execution signals include sampled-action entropy in AAC~\cite{liang2026adaptive}, low-speed transitions in PACE~\cite{nie2026pace}, and denoising-estimate variation in DVAC~\cite{feng2026dvac}. Concurrent GeoAAC~\cite{chen2026geoaac} examines flow-matching denoising geometry to select execution lengths without additional training. Attention-based approaches examine action-token attention in AutoHorizon~\cite{wang2026autohorizon} and observation-attention entropy plateaus in Knowing When to Stop~\cite{xu2026knowingwhen}. Spatial Attention~\cite{park2026spatialattention} forecasts observation sensitivity through action log-likelihood gradients. Generation stability, inter-chunk continuity, and horizon memory are combined in concurrent ChunkTrust~\cite{huang2026chunktrust}, while BCP~\cite{xu2026bcp} learns continuation decisions under task-success and query-cost rewards. WM-Horizon selects the current chunk's execution horizon from the relative per-token attention density of observed and imagined-future visual tokens during WAM joint generation.}

\relatedparagraph{Verification and Replanning.}
Verification methods assess action chunks using feedback or predicted consequences. \textcolor{red}{Feedback-based assessment includes comparing imagined futures with observations to assess remaining actions in FFDC~\cite{wang2026trustimagination}, monitoring task progress to trigger replanning in TempoWAM~\cite{ye2026tempowam}, and detecting visual deviations to initiate correction in VLA-Corrector~\cite{pan2026vlacorrector}. Candidate assessment includes history-conditioned ranking and refinement in Temporal Verification~\cite{wang2026tev}. Concurrent CA$^3$C~\cite{li2026ca3c} predicts candidate consequences with an action-conditioned world model, infers horizons through Bayesian change-point analysis of imagined-future disagreement, and selects the candidate closest to their consensus. Real-time chunking (RTC)~\cite{black2025rtc} addresses latency and transitions through asynchronous generation and action inpainting.}

\relatedparagraph{World Action Models.}
WAMs integrate visual-future prediction with action generation. \textcolor{red}{Joint image--action prediction builds on video pre-training in GR-1~\cite{wu2023gr1}, while VideoVLA~\cite{shen2025videovla} and DreamZero~\cite{ye2026dreamzero} jointly generate video and actions using pretrained video diffusion models. Representation designs include joint video--action latents with decoupled decoding in UVA~\cite{li2025uva} and predictive visual representations conditioning actions in VPP~\cite{hu2025vpp}. Motus~\cite{bi2025motus} connects understanding, video-generation, and action experts in a Mixture-of-Transformers architecture through Tri-model Joint Attention, exposing action-to-video attention. Future-context utilization also varies, with task-progress modulation in ProWAM~\cite{zhu2026prowam} and context reuse between a low-frequency world planner and high-frequency executor in AHA-WAM~\cite{cai2026ahawam}. Mixture of Horizons~\cite{jing2026moh} combines horizons during action modeling and adapts inference through their agreement. Joint visual--action generation provides observed and imagined-future visual tokens, with action-to-visual attention linking actions to these two sources.}

\section{Preliminaries}
\label{sec:preliminaries}

\subsection{Joint Video--Action Generation}
\label{sec:prelim_joint}

\textcolor{red}{Let $x_t$ denote the environment state, partially observed through $o_t$. Given $s_t=(o_t,q_t,\ell)$, comprising observation $o_t$, robot state $q_t$, and instruction $\ell$, a WAM jointly generates actions and imagined visual futures:}
\begin{equation}
    (\hat{\mathbf V}_t,\mathbf A_t)
    \sim p_\theta(\mathbf V,\mathbf A\mid s_t),
    \label{eq:joint_generation}
\end{equation}
where $\hat{\mathbf V}_t$ denotes the imagined visual future and $\mathbf A_t=(a_{t,1},\ldots,a_{t,p})$ is a chunk of $p$ actions.

Visual and action sequences can have different temporal resolutions. For models that expose attention from action tokens to visual tokens, we distinguish tokens representing observations, $\mathcal O$, from those representing imagined futures, $\mathcal F$. Language, proprioceptive, action, and auxiliary tokens belong to neither group. Let $\alpha_{ij}^{(l)}(s_t)$ denote the attention weight from the query associated with action position $i$ to visual token $j$ at layer $l$. The indices of action positions and visual tokens need not correspond to the same temporal positions. The mapping from action positions to attention queries, as well as attention-head aggregation, follows the backbone-specific extraction procedure.

\subsection{Prediction and Execution Horizons}
\label{sec:prelim_horizons}

The prediction horizon $p$ specifies the number of generated actions, whereas the execution horizon $H_t\in\{1,\ldots,p\}$ specifies how many actions are executed before the next observation and replanning. Executing this prefix advances the environment from $x_t$ to $x_{t+H_t}$, where a new observation conditions the next action chunk. Shorter horizons enable more frequent visual correction at greater replanning cost, whereas longer horizons extend commitment to the current prediction. The execution horizon is selected from information available during the current inference pass, without updating the WAM or modifying its generated actions.

\cosmosrevision{For episode $e$, \textcolor{red}{let $C_e$ be its policy invocation count and $n_{e,r}$ the actions executed from invocation $r$.} The episode action total is $N_e=\sum_{r=1}^{C_e}n_{e,r}$, with $0\leq n_{e,r}\leq H_{e,r}\leq p$. Episode termination can truncate the final prefix.}
\providecommand{\methodrevision}[1]{{\color{black}#1}}
\begin{figure*}[t]
\centering
\includegraphics[width=\textwidth]{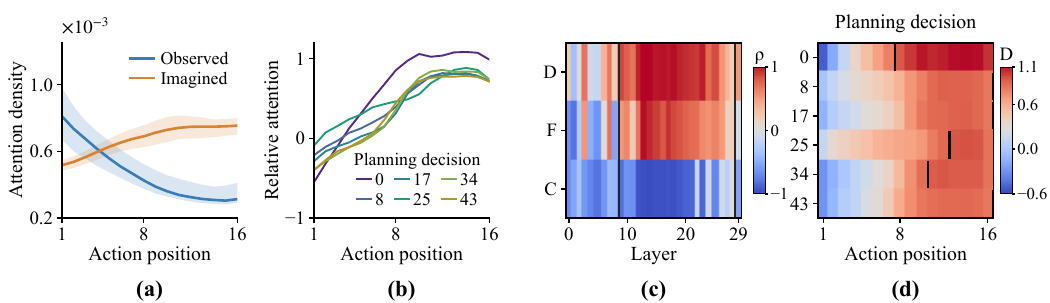}
\caption{Per-token attention densities in Motus. (a) Observed-token and imagined-token mean densities over 437 planning anchors, with interquartile shading. (b) Relative attention sequences across planning decisions. (c) Layer-wise correlations with action position for densities $C,F$ and their log-ratio $D$. Layers 9--28 are averaged in (a,b). (d) Relative attention sequences with execution endpoints marked in black. Attention density denotes a per-token mean, and Relative attention denotes the log-ratio.}
\label{fig:mechanism}
\label{fig:state_dependent}
\end{figure*}

\Needspace{5\baselineskip}
\section{WM-Horizon: Adaptive Execution}
\label{sec:method}

\subsection{Choosing When to Observe}
\label{sec:method_problem}

WM-Horizon chooses how long to execute a generated plan before incorporating new visual evidence. Short prefixes enable earlier correction but require more policy invocations and chunk transitions; long prefixes sustain motion while extending commitment to an earlier prediction. This balance varies by state (Supplementary Section~\ref*{app:theory}).

WM-Horizon compares observed-token and imagined-token mean per-token attention densities along the plan. A calibrated threshold maps their relative-attention sequence to an execution prefix (Fig.~\ref{fig:framework}; Algorithm~\ref{alg:wmh}). After executing the prefix unchanged, the robot observes again and generates the next chunk. The current inference pass supplies the sequence.

\subsection{From Observation to Imagination}
\label{sec:method_exposure}

Across 437 Motus planning anchors, observed-token mean per-token attention density decreases with action position, while imagined-token density increases (Fig.~\ref{fig:mechanism}(a)). Their relative density varies across decisions (b,d), with layer-dependent trends (c). These patterns motivate comparing the two densities for each chunk.

\textcolor{red}{At action position $i$ and layer $l$, mean per-token attention densities for observed and imagined tokens are:}
\begin{equation}
\begin{aligned}
    C_i^{(l)}(s)
    &=\frac{1}{|\mathcal O|}
    \sum_{j\in\mathcal O}\alpha_{ij}^{(l)}(s),\\
    F_i^{(l)}(s)
    &=\frac{1}{|\mathcal F|}
    \sum_{j\in\mathcal F}\alpha_{ij}^{(l)}(s).
\end{aligned}
\label{eq:attention_density}
\end{equation}
We define relative per-token attention density as their log-ratio:
\begin{equation}
    D_i^{(l)}(s)
    =
    \log\frac{F_i^{(l)}(s)+\epsilon}
    {C_i^{(l)}(s)+\epsilon},
\label{eq:relative_attention}
\end{equation}
where $\epsilon>0$ ensures numerical stability. A positive $D_i^{(l)}$ means $F_i^{(l)}>C_i^{(l)}$; a negative value means the reverse, and zero means equality. The ratio compares per-token means, not total attention mass over each token group. We abbreviate this quantity as relative attention.

For backbone $b$, we average the layer-wise log-ratios over selected layers $\mathcal L_b$:
\begin{equation}
    \bar D_i(s)
    =
    \frac{1}{|\mathcal L_b|}
    \sum_{l\in\mathcal L_b}D_i^{(l)}(s).
\label{eq:attention_aggregation}
\end{equation}
Here, $\bar D_i(s)$ is the layer-averaged relative per-token attention density, computed by averaging log-ratios. We call the action-indexed sequence $\{\bar D_i(s)\}_{i=1}^{p}$ the relative-attention sequence. \textcolor{red}{Each value compares the two visual sources at one action position; the sequence is used to select the chunk's execution prefix.}

\paragraph{Backbone-specific extraction.}
Motus exposes action queries through its action expert and visual keys through joint attention with its video expert~\cite{bi2025motus}. The conditioning video frame identifies observed tokens, and generated frames identify imagined-future tokens. Cosmos-Policy instead encodes actions and visual observations as latent frames in a shared video diffusion sequence~\cite{kim2026cosmos}. We identify its visual-source groups by frame assignment and aggregate the queries associated with each action step through the tokenizer geometry. Both adapters produce the action-indexed sequence $\bar D_i$, while accommodating different token layouts and query mappings.

\Needspace{5\baselineskip}
\subsection{Selecting the Execution Horizon}
\label{sec:method_calibration}

\cosmosrevision{We map the relative-attention sequence to an execution prefix using a backbone-specific threshold $\tau_b$. For Motus, a reference horizon $H_{\mathrm{ref}}<p$ sets the nominal execution scale. We calibrate the threshold as the median score at the first position beyond that reference prefix,}
\begin{equation}
    \tau_b
    =
    \operatorname{Median}_{s\in\mathcal C_b}
    \bar D_{H_{\mathrm{ref}}+1}(s),
\label{eq:calibrated_threshold}
\end{equation}
\cosmosrevision{where $\mathcal C_b$ denotes the Motus calibration inputs. Cosmos-Policy settings are given in Supplementary Section~\ref*{app:cosmos}.}

For Motus, hard prefix selection uses the first threshold crossing to determine the execution horizon,
\begin{equation}
\begin{aligned}
    i^\star(s)
    &=\min\{i\in\{1,\ldots,p\}:
    \bar D_i(s)\geq\tau_b\},\\
    H_{\mathrm{hard}}(s)
    &=
    \begin{cases}
    \max\{H_{\min},i^\star(s)-1\},
    &\text{if a crossing exists},\\
    p,&\text{otherwise}.
    \end{cases}
\end{aligned}
\label{eq:relative_horizon}
\end{equation}
\begin{algorithm}[t]
\small
\caption{WM-Horizon \cosmosrevision{with hard or soft prefix selection}}
\label{alg:wmh}
\begin{algorithmic}[1]
\REQUIRE Frozen WAM $f_\theta^{(b)}$, input $s_t$, \textcolor{red}{planning index $r$ (starting at zero)}, adapter $\mathcal A_b$, layers $\mathcal L_b$, threshold $\tau_b$, parameters $H_{\min},H_{\mathrm{ws}},W,\epsilon$, \cosmosrevision{prefix estimator $\rho_b$ and temperature $T_b$}.
\ENSURE Generated action chunk $\mathbf A_t$ and execution horizon $H_t$.
\STATE $(\mathbf A_t,\mathcal T)\gets
\textsc{InferWithTrace}(f_\theta^{(b)},s_t)$
\STATE $p_t\gets|\mathbf A_t|$
\IF{$r<W$}
    \STATE $H_t\gets\min(p_t,H_{\mathrm{ws}})$
\ELSE
    \STATE $\{C_i^{(l)},F_i^{(l)}\}\gets
    \mathcal A_b(\mathcal T,p_t,\mathcal L_b)$
    \FOR{$i=1,\ldots,p_t$}
        \STATE $\bar D_i\gets
        \dfrac{1}{|\mathcal L_b|}
        \sum_{l\in\mathcal L_b}
        \log\left(
        \dfrac{F_i^{(l)}+\epsilon}
        {C_i^{(l)}+\epsilon}
        \right)$
    \ENDFOR
    \STATE \textcolor{red}{$\bar{\mathbf D}\gets(\bar D_1,\ldots,\bar D_{p_t})$}
    \STATE \cosmosrevision{$H_t\gets\textsc{PrefixLength}(\bar{\mathbf D},\tau_b,\rho_b,T_b,H_{\min},p_t)$}
    \STATE \hspace{1em}using Eqs.~\ref{eq:main_prefix_counts}--\ref{eq:backbone_horizon}
\ENDIF
\RETURN $(\mathbf A_t,H_t)$
\end{algorithmic}
\end{algorithm}

Here, $1\leq H_{\min}\leq p$ denotes the minimum execution length. To express both estimators through prefix membership, define the cumulative score $\widetilde D_i(s)=\max_{1\leq j\leq i}\bar D_j(s)$. A position belongs to the hard prefix only while this cumulative score remains below the threshold. The hard count and its soft relaxation are
\begin{equation}
\begin{aligned}
    h_{\mathrm{hard}}(s)
    &=\sum_{i=1}^{p}\mathbf 1[\widetilde D_i(s)<\tau_b],\\
    h_{\mathrm{soft}}(s)
    &=\sum_{i=1}^{p}\sigma\!\left(
    \frac{\tau_b-\widetilde D_i(s)}{T_b}\right),
\end{aligned}
\label{eq:main_prefix_counts}
\end{equation}
where $\sigma(z)=(1+e^{-z})^{-1}$ and $T_b>0$ controls the softness of prefix membership. With a crossing, $h_{\mathrm{hard}}=i^\star-1$, recovering Eq.~\ref{eq:relative_horizon} after minimum-length clipping.

\vspace{-4pt}
\paragraph{Backbone-specific prefix selection.}
Motus uses the hard count, while Cosmos-Policy uses the soft count. Let $h_{\rho_b}$ denote the count selected by the backbone-specific estimator $\rho_b\in\{\mathrm{hard},\mathrm{soft}\}$. Both backbones use the same rounding and clipping rule,
\begin{equation}
H_{\mathrm{rel}}^{(b)}(s)=\!
\left\{\renewcommand{\arraystretch}{1.2}\begin{array}{@{}l@{\hspace{1pt}}l@{}}
    p,&\max_i\bar D_i(s)<\tau_b\\
    \operatorname{clip}\!\left(
    \lfloor h_{\rho_b}(s)+\tfrac12\rfloor,H_{\min},p\right)
    &\text{otherwise}.
\end{array}\right.
\label{eq:backbone_horizon}
\end{equation}
where $\operatorname{clip}(x,a,b)=\min\{b,\max\{a,x\}\}$. The hard count is integer-valued, and the soft count is rounded to the nearest integer, with half-integers rounded upward. Both estimators select the full chunk when the sequence remains below the threshold. \textcolor{red}{Supplementary Sections~\ref*{app:soft_prefix} and~\ref*{app:cosmos} detail estimator relationships and Cosmos-Policy configuration.}

\subsection{Execution with Visual Feedback}
\label{sec:method_controller}

\textcolor{red}{Reference-horizon initialization (RHI) uses a fixed horizon for the first $W$ planning decisions ($r=0,\ldots,W-1$), then the backbone-specific horizon in Eq.~\ref{eq:backbone_horizon},}
\begin{equation}
    H_{\mathrm{exec}}(s_t,r)
    =
    \begin{cases}
    \min(p_t,H_{\mathrm{ws}}),&r<W,\\
    H_{\mathrm{rel}}^{(b)}(s_t),&r\geq W.
    \end{cases}
\label{eq:adaptive_horizon}
\end{equation}

\textcolor{red}{At each planning decision, WM-Horizon generates an action chunk and selects its execution horizon using Eq.~\ref{eq:adaptive_horizon}. It executes the prefix unchanged until completion or episode termination; if the episode continues, a new observation conditions the next invocation. WM-Horizon reuses attention from the current inference pass, without updating the backbone, requiring auxiliary predictors, or generating additional candidate rollouts.}

\section{Experiments}
\label{sec:experiments}
Our experiments address three questions.
\textbf{RQ1:} Does WM-Horizon improve the trade-off between success and replanning over fixed and random horizons?
\textbf{RQ2:} \textcolor[rgb]{0,0,0}{Does comparing observed and imagined visual sources improve on either source alone, and does selecting horizons from the current relative attention sequence add value beyond reproducing a task specific horizon distribution?}
\textbf{RQ3:} Do the observed benefits extend to randomized scenes, another WAM architecture, and physical manipulation?

\begin{table*}[t]
\centering
\caption{Success rates (SR, \%) on 15 RoboTwin tasks using a frozen Motus checkpoint with a 16-action prediction horizon. Results are mean $\pm$ sample standard deviation over three seeds. AutoHorizon~\cite{wang2026autohorizon} selects horizons from action self-attention. The final row reports task-average SR; bold indicates the highest mean SR per task.}
\label{tab:robotwin_main}
\small
\setlength{\tabcolsep}{4pt}
\renewcommand{\arraystretch}{1.06}
\begin{tabular*}{\textwidth}{@{\extracolsep{\fill}}lccccc@{}}
\toprule
\textbf{Task} & \textbf{Fixed-16} & \textbf{Fixed-12} & \textbf{Random Horizon} & \textbf{AutoHorizon}~\cite{wang2026autohorizon} & \textbf{WMH (Ours)}\\
\midrule
Place Mouse Pad & 61.67 $\pm$ 4.51 & 68.67 $\pm$ 5.77 & 75.33 $\pm$ 3.51 & 38.33 $\pm$ 4.04 & \textbf{83.00 $\pm$ 5.57}\\
Move Stapler Pad & \textbf{80.00 $\pm$ 2.00} & 61.67 $\pm$ 3.21 & 59.67 $\pm$ 5.51 & 42.00 $\pm$ 2.65 & 79.00 $\pm$ 6.56\\
Place A2B Right & 85.67 $\pm$ 0.58 & 87.67 $\pm$ 2.08 & 91.67 $\pm$ 2.08 & 61.33 $\pm$ 2.52 & \textbf{92.67 $\pm$ 2.89}\\
Place Bread Skillet & 89.00 $\pm$ 2.00 & 91.67 $\pm$ 3.21 & 88.33 $\pm$ 2.08 & 87.67 $\pm$ 5.51 & \textbf{93.33 $\pm$ 1.15}\\
Put Bottles Dustbin & 84.00 $\pm$ 6.00 & 93.33 $\pm$ 0.58 & 90.33 $\pm$ 1.53 & 82.67 $\pm$ 4.51 & \textbf{95.00 $\pm$ 1.00}\\
Adjust Bottle & 89.00 $\pm$ 5.20 & 91.33 $\pm$ 1.53 & 87.33 $\pm$ 5.51 & 81.67 $\pm$ 3.21 & \textbf{91.67 $\pm$ 2.52}\\
Beat Block Hammer & 95.67 $\pm$ 2.52 & 98.00 $\pm$ 1.00 & 96.67 $\pm$ 3.51 & 97.33 $\pm$ 2.52 & \textbf{99.00 $\pm$ 1.00}\\
Handover Block & 77.67 $\pm$ 4.51 & 85.67 $\pm$ 2.08 & 81.67 $\pm$ 3.06 & \textbf{87.33 $\pm$ 0.58} & 84.00 $\pm$ 4.00\\
Place Object Scale & 90.33 $\pm$ 2.08 & 90.33 $\pm$ 3.06 & 90.00 $\pm$ 3.61 & 86.00 $\pm$ 1.73 & \textbf{95.00 $\pm$ 1.00}\\
Pick Diverse Bottles & 80.33 $\pm$ 4.93 & \textbf{88.33 $\pm$ 2.52} & 84.00 $\pm$ 5.20 & 81.00 $\pm$ 4.58 & 88.00 $\pm$ 1.00\\
Blocks Ranking Size & 70.33 $\pm$ 2.08 & \textbf{76.33 $\pm$ 3.06} & 74.67 $\pm$ 2.52 & 73.33 $\pm$ 4.04 & 75.33 $\pm$ 2.31\\
Move Can Pot & 33.00 $\pm$ 4.36 & 81.33 $\pm$ 2.52 & \textbf{92.00 $\pm$ 3.61} & 41.33 $\pm$ 6.03 & 91.33 $\pm$ 1.53\\
Place Dual Shoes & 92.67 $\pm$ 2.52 & \textbf{96.67 $\pm$ 0.58} & 94.33 $\pm$ 2.08 & 94.33 $\pm$ 0.58 & 94.33 $\pm$ 2.52\\
Place Can Basket & \textbf{80.33 $\pm$ 3.21} & 53.00 $\pm$ 7.00 & 77.00 $\pm$ 4.58 & 79.33 $\pm$ 4.16 & 78.33 $\pm$ 2.08\\
Lift Pot & 98.33 $\pm$ 1.53 & \textbf{99.33 $\pm$ 0.58} & 98.00 $\pm$ 0.00 & 99.00 $\pm$ 1.73 & 98.33 $\pm$ 0.58\\
\midrule
\textbf{Average} & 80.53 $\pm$ 0.42 & 84.22 $\pm$ 0.50 & 85.40 $\pm$ 0.69 & 75.51 $\pm$ 0.94 & \textbf{89.22 $\pm$ 0.69}\\
\bottomrule
\end{tabular*}
\end{table*}

\subsection{Experimental Setup}
\label{sec:exp_setup}
\noindent\textbf{Backbones.}
\emph{Motus.}
Motus~\cite{bi2025motus} connects understanding, video generation, and action experts through joint attention. Action and future-video tokens interact conditioned on the current observation, exposing attention to observed and imagined visual context. We evaluate Motus on RoboTwin 2.0 with a prediction horizon of 16 actions.

\emph{Cosmos-Policy.}
Cosmos-Policy~\cite{kim2026cosmos} jointly generates actions and future observations with a video diffusion transformer. We use its public 2B RoboCasa checkpoint with a 32-action prediction horizon and soft prefix selection after RHI. Supplementary Section~\ref*{app:cosmos} details attention extraction and configuration. Both backbones remain frozen during evaluation. WM-Horizon modifies only the execution horizon of each chunk, preserving the generated actions.

\noindent\textbf{Benchmarks.}
\emph{RoboTwin 2.0.}
RoboTwin 2.0~\cite{chen2025robotwin2} comprises 50 dual-arm manipulation tasks. We evaluate \emph{demo\_clean}, with uncluttered scenes and no domain randomization, and \emph{demo\_randomized}, with distractors and variations in background, lighting, and tabletop height. Main results use three seeds on 15 representative tasks (Table~\ref{tab:robotwin_main}). The signal ablation reports one of those seeds (Table~\ref{tab:signal_ablation}); the RHI ablation reports three seeds (Table~\ref{tab:rhi_ablation}). Replanning efficiency is evaluated on seven tasks (Table~\ref{tab:efficiency}), and the complete 50-task results appear in Supplementary Table~\ref*{tab:robotwin_full50}.

\emph{RoboCasa.}
RoboCasa~\cite{nasiriany2024robocasa} provides realistic kitchen scenes with interactive furniture, appliances, and household objects. We evaluate eight tasks involving object placement, door and drawer operation, and appliance use. Its single-arm setting complements RoboTwin's dual-arm tasks.

\vspace{1mm}
\noindent\textbf{Baselines.}
We compare WM-Horizon with fixed horizons, Random Horizon, and AutoHorizon~\cite{wang2026autohorizon}. \emph{Fixed-$H$} executes $H$ actions before observing and replanning, with $H\in\{4,8,12,16\}$ for Motus.

\emph{Random Horizon} samples execution lengths independently of the current observation, generated chunk, and attention. The separate \emph{Matched Random} ablation uses WM-Horizon's RHI schedule, then independently samples from its frozen, task-specific horizon distribution (Supplementary Section~\ref*{app:baselines}). \emph{AutoHorizon} uses action self-attention to select execution lengths. We apply its published procedure to the same frozen Motus checkpoint, 16-action prediction horizon, and 15 RoboTwin tasks under the same protocol.

\vspace{1mm}
\noindent\textbf{Evaluation Settings and Metrics.}
\label{sec:eval_metrics}
RoboTwin uses 100 episodes per task and seed; RoboCasa uses 50 per task. All horizon strategies share the same frozen policy within each backbone. SR measures the percentage of successful episodes. Calls/Episode averages policy invocations over all episodes, including the initial call. Fewer calls indicate greater replanning efficiency at equal or higher SR.

Mean Executed H averages actions executed per policy invocation, including final prefixes truncated by episode termination. For real-world experiments, Calls/Success averages invocations over successful trials, including the initial call. Supplementary Section~\ref*{app:metric_accounting} details metric accounting.

\subsection{Simulation Results}
\label{sec:exp_main}
{\color{black}We evaluate task success and replanning efficiency jointly on RoboTwin 2.0 and RoboCasa, and examine robustness across scene conditions.}

\vspace{1mm}
\noindent\textbf{RoboTwin 2.0 Benchmark.}
{\color{black}Table~\ref{tab:robotwin_main} compares execution strategies on 15 manipulation tasks. The preferred fixed horizon varies across tasks: Fixed-12 outperforms Fixed-16 on \emph{Move Can Pot} and \emph{Handover Block}, whereas the opposite holds for \emph{Move Stapler Pad} and \emph{Place Can Basket}. This reversal indicates that the benefit of execution length depends on the task, rather than following a consistent preference for shorter or longer chunks.}

{\definecolor{red}{RGB}{0,0,0}\textcolor{red}{{\definecolor{red}{RGB}{0,0,0}\textcolor{red}{WMH achieves the highest average success rate of 89.22\% on 15 tasks, improving over Fixed-12 and Random Horizon by 5.0 and 3.8 percentage points, respectively.}} We also evaluate the complete 50-task RoboTwin benchmark, where WMH improves average success over both Fixed-16 and Random Horizon by 1.20 percentage points (Supplementary Table~\ref*{tab:robotwin_full50}). This evaluation shows that WMH retains an overall advantage across the full benchmark.}}

\begin{table*}[!t]
\centering
\caption{Cosmos-Policy SR and Calls/Episode on eight RoboCasa tasks (50 episodes each); the final row averages tasks.}
\label{tab:cosmos_robocasa}
\small
\setlength{\tabcolsep}{2pt}
\renewcommand{\arraystretch}{1.06}
\begin{tabular*}{\textwidth}{@{\extracolsep{\fill}}lrrrrrrrr@{}}
\toprule
\textbf{Task}
& \multicolumn{2}{c}{\textbf{Fixed-8}}
& \multicolumn{2}{c}{\textbf{Fixed-16}}
& \multicolumn{2}{c}{\textbf{Fixed-32}}
& \multicolumn{2}{c}{\textbf{WMH (Ours)}}\\
\cmidrule(lr){2-3} \cmidrule(lr){4-5} \cmidrule(lr){6-7} \cmidrule(lr){8-9}
& \textbf{SR (\%)} $\uparrow$ & \textbf{Calls/Episode} $\downarrow$
& \textbf{SR (\%)} $\uparrow$ & \textbf{Calls/Episode} $\downarrow$
& \textbf{SR (\%)} $\uparrow$ & \textbf{Calls/Episode} $\downarrow$
& \textbf{SR (\%)} $\uparrow$ & \textbf{Calls/Episode} $\downarrow$\\
\midrule
PnPCabToCounter & 16.00 & 59.08 & 26.00 & 29.28 & 14.00 & 15.08 & 30.00 & 29.30\\
PnPCounterToCab & 54.00 & 48.02 & 62.00 & 22.22 & 48.00 & 11.96 & 56.00 & 21.35\\
OpenDoubleDoor & 50.00 & 112.36 & 90.00 & 46.64 & 96.00 & 22.18 & 96.00 & 28.25\\
TurnOffSinkFaucet & 80.00 & 38.60 & 72.00 & 19.82 & 88.00 & 8.10 & 96.00 & 12.05\\
CoffeeServeMug & 34.00 & 65.24 & 46.00 & 30.02 & 60.00 & 13.68 & 30.00 & 26.45\\
CloseDoubleDoor & 82.00 & 55.28 & 90.00 & 26.00 & 86.00 & 13.96 & 94.00 & 13.15\\
CloseSingleDoor & 86.00 & 34.46 & 94.00 & 16.56 & 98.00 & 7.96 & 100.00 & 8.05\\
TurnOnSinkFaucet & 62.00 & 41.28 & 60.00 & 21.58 & 60.00 & 10.90 & 100.00 & 11.00\\
\midrule
Average & 58.00 & 56.79 & 67.50 & 26.52 & 68.75 & \textbf{12.98} & \textbf{75.25} & 18.70\\
\bottomrule
\end{tabular*}
\end{table*}

\setcounter{topnumber}{2}
\begin{table}[t]
\centering
\caption{Task-average SR, Calls/Episode, and Mean Executed H on seven representative RoboTwin tasks using Motus.}
\label{tab:efficiency}
\small
\setlength{\tabcolsep}{2pt}
\renewcommand{\arraystretch}{1.0}
\begin{tabular*}{\linewidth}{@{\extracolsep{\fill}}lccc@{}}
\toprule
\textbf{Method} & \textbf{SR (\%)} $\uparrow$ & \shortstack{\textbf{Calls/}\\\textbf{Episode}} $\downarrow$ & \shortstack{\textbf{Mean}\\\textbf{Executed H}}\\
\midrule
Fixed-4 & 33.14 & 128.00 & 4.00\\
Fixed-8 & 49.57 & 46.50 & 8.00\\
Fixed-12 & 83.43 & 18.60 & 12.00\\
Fixed-16 & 72.43 & 16.50 & 16.00\\
Random Horizon & 83.86 & 27.20 & 8.91\\
\textbf{WMH (Ours)} & \textbf{89.29} & \textbf{15.80} & 11.96\\
\bottomrule
\end{tabular*}
\end{table}

\begin{table}[t]
\centering
\caption{Attention-signal ablation on the 15 RoboTwin tasks in Table~\ref{tab:robotwin_main}. All variants use the same seed, selected from the three seeds used in Table~\ref{tab:robotwin_main}. Matched Random follows RHI and samples from the frozen, task-specific WM-Horizon distribution.}
\label{tab:signal_ablation}
\small
\setlength{\tabcolsep}{3pt}
\begin{tabular*}{\linewidth}{@{\extracolsep{\fill}}lccc@{}}
\toprule
\textbf{Variant} & \textbf{SR (\%)} $\uparrow$ & \shortstack{\textbf{Calls/}\\\textbf{Episode}} $\downarrow$ & \shortstack{\textbf{Mean}\\\textbf{Executed H}}\\
\midrule
\parbox[t]{0.31\linewidth}{\raggedright Observation-only} & 71.47 & 19.77 & 11.40\\
\parbox[t]{0.31\linewidth}{\raggedright Imagination-only} & 86.20 & 22.43 & 10.57\\
\parbox[t]{0.31\linewidth}{\raggedright Matched Random} & 87.60 & 13.11 & 12.71\\
\parbox[t]{0.31\linewidth}{\raggedright WMH (Ours)} & 90.00 & 12.35 & 11.93\\
\bottomrule
\end{tabular*}
\end{table}

\begin{table}[t]
\centering
\caption{Effect of reference-horizon initialization (RHI) on WM-Horizon across 15 RoboTwin tasks. Entries report mean $\pm$ standard deviation over three seeds.}
\label{tab:rhi_ablation}
\small
\setlength{\tabcolsep}{6pt}
\renewcommand{\arraystretch}{1.05}
\begin{tabular*}{\linewidth}{@{\extracolsep{\fill}}lc@{}}
\toprule
\textbf{Variant} & \textbf{Average SR (\%)} $\uparrow$\\
\midrule
WMH w/o RHI & 88.42 $\pm$ 0.74\\
\textbf{WMH (Ours)} & \textbf{89.22 $\pm$ 0.69}\\
\bottomrule
\end{tabular*}
\end{table}

\vspace{1mm}
\noindent\textbf{Replanning efficiency.}
{\color{black}Table~\ref{tab:efficiency} examines the trade-off between success and replanning on seven representative RoboTwin tasks. Short fixed horizons incur frequent policy invocations without improving success. Longer horizons reduce calls, but full-chunk execution compromises task completion. Neither more frequent feedback nor longer uninterrupted execution alone resolves this trade-off.}

{\color{black}WMH achieves the highest success and fewest policy invocations among the evaluated strategies. Its mean execution length remains nearly identical to Fixed-12, yet it succeeds more often with fewer calls per episode. This comparison supports adapting execution length within a rollout rather than uniformly shortening or extending every chunk.}

\vspace{2mm}
\noindent\textbf{Relative Attention for Horizon Selection.}
{\definecolor{red}{RGB}{0,0,0}\textcolor{red}{The visual source ablations in Table~\ref{tab:signal_ablation} support comparing observed and imagined visual information for horizon selection. {\definecolor{red}{RGB}{0,0,0}\textcolor{red}{Imagination only performs better than observation only; relative attention further improves success by 3.80 percentage points over imagination only while requiring fewer policy invocations.}} Observed token attention provides context for interpreting imagined token attention, making their relative density more effective than either source alone.}}

{\definecolor{red}{RGB}{0,0,0}\textcolor{red}{Matched Random tests whether the selected horizon should correspond to the current chunk. It retains WMH's initialization and task specific horizon distribution but samples independently of the current attention sequence. WMH achieves higher success with fewer invocations despite a shorter mean executed prefix. This supports using the current relative attention sequence to select execution horizons, rather than reproducing their task level distribution.}}

\vspace{2mm}
\noindent\textbf{Effect of Reference-Horizon Initialization.}
{\definecolor{red}{RGB}{0,0,0}\textcolor{red}{RHI sets a fixed execution horizon for the first few planning decisions before applying attention-guided selection. We remove this initial schedule to assess how much it contributes to the overall result. {\definecolor{red}{RGB}{0,0,0}\textcolor{red}{Without RHI, WMH achieves 88.42\% average success, compared with 89.22\% with initialization, an additional gain of 0.80 percentage points (Table~\ref{tab:rhi_ablation}).}} The benefit therefore extends beyond the initial fixed schedule to adaptive horizon selection during subsequent execution.}}

\begin{table*}[!t]
\centering
\caption{Real-world manipulation with a shared Motus policy and 20 trials per task and strategy. Calls/Ep. averages policy invocations over all trials. Calls/Success averages policy invocations over successful trials, including the initial request. The Overall row reports total successes and unweighted task averages.}
\label{tab:realworld_results}
\small
\setlength{\tabcolsep}{2pt}
\renewcommand{\arraystretch}{1.08}
\begin{tabular*}{\textwidth}{@{\extracolsep{\fill}}lccccccccc@{}}
\toprule
& \multicolumn{3}{c}{\textbf{Fixed-32}}
& \multicolumn{3}{c}{\textbf{Fixed-16}}
& \multicolumn{3}{c}{\textbf{WMH (Ours)}}\\
\cmidrule(lr){2-4}
\cmidrule(lr){5-7}
\cmidrule(lr){8-10}
\textbf{Task}
& \textbf{Successes} & \textbf{Calls/Ep.} & \textbf{Calls/Success}
& \textbf{Successes} & \textbf{Calls/Ep.} & \textbf{Calls/Success}
& \textbf{Successes} & \textbf{Calls/Ep.} & \textbf{Calls/Success}\\
\midrule
Peach pick-and-place & 10/20 & 10.95 & 5.90 & 14/20 & 18.50 & 12.71 & 18/20 & 8.25 & 7.22\\
Paper-ball disposal  & 7/20 & 12.25 & 5.29 & 11/20 & 21.25 & 12.45 & 16/20 & 10.75 & 8.63\\
Plastic bottle disposal & 9/20 & 11.50 & 6.00 & 12/20 & 20.50 & 12.83 & 17/20 & 9.25 & 8.18\\
\midrule
Overall & 26/60 & 11.57 & 5.73 & 37/60 & 20.08 & 12.67 & 51/60 & 9.42 & 8.01\\
\bottomrule
\end{tabular*}
\end{table*}
\subsection{Execution Analysis and Generalization}
\label{sec:exp_mechanism}
\begin{figure}[t]
\centering
\includegraphics[width=\linewidth]{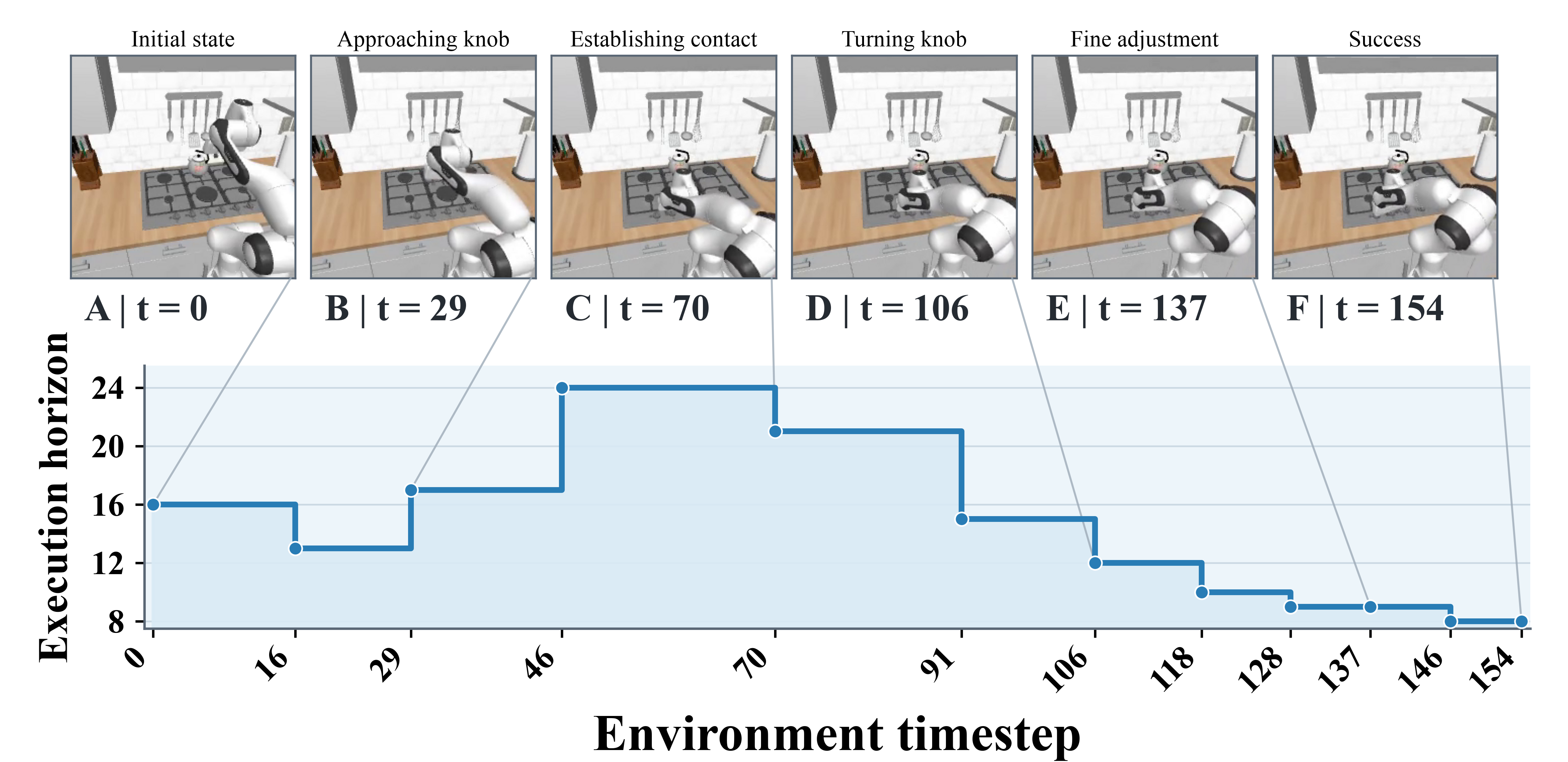}
\caption{Adaptive execution in a successful RoboCasa knob-turning episode. Selected frames are linked to the execution horizon at corresponding timesteps.}
\label{fig:robocasa_trajectory}
\end{figure}

Figure~\ref{fig:robocasa_trajectory} illustrates the selected execution horizons in a successful RoboCasa knob-turning episode. After an initial decrease, the horizon increases during the approach and remains relatively long when contact is established. It then decreases through turning and fine adjustment, bringing observations closer together toward task completion. \textcolor[rgb]{0,0,0}{This single rollout illustrates how selected horizons can alternate sustained execution with more frequent feedback.}

\vspace{2mm}
{\color{black}To examine whether the benefits persist under changed scene conditions, we evaluate Motus with randomized distractors, backgrounds, lighting, and tabletop heights on 15 RoboTwin tasks. WMH achieves 84.33\% average success, exceeding the strongest baseline, Random Horizon, by 2.73 percentage points. This supports its robustness under the evaluated visual and spatial perturbations. \textcolor{red}{Table~\ref{tab:ood_robotwin} reports all evaluated baselines; WMH retains the highest average success under these scene perturbations.}}

\vspace{1mm}
{\definecolor{red}{RGB}{0,0,0}\textcolor{red}{The Cosmos-Policy evaluation tests whether the visual source comparison can guide execution in another WAM architecture. Table~\ref{tab:cosmos_robocasa} shows that WMH improves task success while reducing policy invocations relative to Fixed-16. Compared with full-chunk execution under Fixed-32, WMH instead uses more frequent feedback to achieve higher success. These results support the applicability of relative attention for horizon selection across the two architectures, with the balance between task success and policy invocations depending on the reference horizon.}} {\definecolor{red}{RGB}{0,0,0}\textcolor{red}{{\definecolor{red}{RGB}{0,0,0}\textcolor{red}{WMH underperforms both fixed horizons on CoffeeServeMug and improves success on TurnOffSinkFaucet.}}}} Supplementary Section~\ref*{app:trajectories} analyzes RoboTwin failure cases.

\begin{table}[!t]
\centering
\caption{Average Motus success (\%) on 15 RoboTwin tasks with randomized clutter, backgrounds, lighting, and tabletop heights.}
\label{tab:ood_robotwin}
\small
\setlength{\tabcolsep}{3pt}
\renewcommand{\arraystretch}{1.0}
\begin{tabular*}{\linewidth}{@{\extracolsep{\fill}}lc@{}}
\toprule
\textbf{Method} & \textbf{Average Success Rate (\%)}\\
\midrule
Fixed-12 & 81.13\\
Fixed-16 & 79.67\\
Random Horizon & 81.60\\
AutoHorizon~\cite{wang2026autohorizon} & 77.40\\
\textbf{WMH (Ours)} & \textbf{84.33}\\
\bottomrule
\end{tabular*}
\end{table}

\subsection{Real-World Experiments}
\label{sec:exp_realworld}

\noindent\textbf{Setup.}
We evaluate WMH on three manipulation tasks using a Galaxea R1 Pro dual-arm robot equipped with three RGB cameras. A shared Motus policy is fine-tuned using 490 successful demonstrations collected across seven tasks, with a 97:3 split of episodes for training and validation. Fixed-16, Fixed-32, and WMH use the same policy checkpoint and 48-action prediction horizon. Further implementation and deployment details are provided in Supplementary Sec.~\ref*{app:realworld}.

\vspace{1mm}
\noindent\textbf{Results.} Adaptive execution improves task completion without the invocation cost of uniformly shorter horizons (Table~\ref{tab:realworld_results}). Across the three tasks, WMH completes 51 of 60 trials, compared with 37 for Fixed-16 and 26 for Fixed-32, and achieves the lowest Calls/Episode on every task. Shortening the fixed horizon also improves success, but increases policy invocations, showing why feedback frequency alone does not explain WMH's advantage.

Among successful trials, WMH uses fewer invocations than Fixed-16 and more than Fixed-32. Its higher completion rate therefore comes with a different balance of feedback and uninterrupted execution, rather than the fewest calls under every metric. Together, the success and invocation results demonstrate the value of adapting observation timing in physical manipulation.

\section{Conclusion}

WAM action queries interact with observed and imagined future visual tokens. In our Motus case study, mean attention density for observed visual tokens decreases while that for imagined future visual tokens increases across action positions within a chunk. Their relative attention also varies across planning decisions, even at the same action position. WM-Horizon uses this relative attention sequence to select an execution horizon for each chunk, reusing attention from the current inference pass without additional training or changing generated actions. Evaluations with two WAM backbones in simulation and a shared Motus policy on three real world manipulation tasks show a favorable balance between task success and policy invocation frequency relative to the evaluated fixed horizon baselines.

\vspace{1mm}
\noindent\textbf{Limitations and Future Work.}
WMH requires identifiable observed and imagined visual tokens, with attention extraction and calibration adapted to each backbone. Its benefits vary across tasks with different demands for visual feedback and uninterrupted execution. Future work could explore calibration transfer across environments and use visual changes during execution to time observations.

\section*{LLM Usage Statement}
OpenAI Codex assisted with editing and refining author-produced text, related work and citations, code, and LaTeX. The authors take full responsibility for all submitted content, regardless of any LLM or AI-tool use.

{
    \small
    \bibliographystyle{ieeenat_fullname}
    \bibliography{main}
}

\clearpage
\maketitlesupplementary
\appendix
\makeatletter
\setlength{\@dblfptop}{0pt}
\setlength{\@dblfpsep}{16pt}
\setlength{\@dblfpbot}{0pt plus 1fil}
\renewcommand{\paragraph}{\@startsection{paragraph}{4}{\z@}%
  {6pt}{-1em}{\normalfont\normalsize\bfseries}}
\makeatother

\section*{Supplementary Overview}
This supplement details attention extraction, execution rules, and experiments
for WM-Horizon (WMH). The sections provide implementation details and results.
\begin{itemize}
    \setlength{\itemsep}{1pt}
    \item \hyperref[app:implementation]{Section~\ref*{app:implementation}, Motus Implementation} defines relative per-token attention density from observed and imagined visual tokens, \currentrevision{specifies the execution horizon}, and specifies reference-horizon initialization.
    \item \hyperref[app:cosmos]{Section~\ref*{app:cosmos}, Cosmos-Policy Implementation} \currentrevision{derives a continuous relaxation of discrete horizon selection and analyzes its limiting relationship with the discrete formulation as the relaxation parameter approaches zero. The derivation uses relative attention at each action step.}
    \item \hyperref[app:setup]{Section~\ref*{app:setup}, Experimental Setup} presents the benchmarks, comparison methods, and evaluation metrics. We also sample execution lengths from the WM-Horizon distribution to test whether selecting a horizon for the current state improves task success.
    \item \hyperref[app:additional]{Section~\ref*{app:additional}, Additional Results} compares relative attention with observation-only and imagination-only scores, and examines the contribution of state-dependent horizon selection. Task-level results identify settings in which adaptive execution improves or reduces success.
    \item \hyperref[app:theory]{Section~\ref*{app:theory}, Execution-Horizon Analysis} derives an execution-horizon objective that combines replanning cost with the loss incurred by continuing without a new observation. Under a linear loss assumption, we obtain the continuous optimum and its integer solution, and examine how both depend on the planning state.
    \item \hyperref[app:realworld]{Section~\ref*{app:realworld}, Real-World Experiments} describes the robot platform, camera configuration, and policy deployment, together with the demonstration dataset and its training and validation split. It also details the three evaluated manipulation tasks and the comparison between fixed-prefix and attention-guided execution.
    \item \hyperref[app:trajectories]{Section~\ref*{app:trajectories}, Comparative Execution Trajectories} presents task-matched simulation trajectories grouped by outcome. Frame annotations identify environment timesteps and chunk horizons.
\end{itemize}

\section{Motus Implementation}
\label{app:implementation}

\subsection{Relative Attention}
\label{app:attention}

Relative attention denotes the log-ratio of imagined-token to observed-token mean per-token attention density, as defined in main-paper Eqs.~\ref{eq:attention_density}--\ref{eq:relative_attention}. The relative-attention sequence comprises the layer-averaged log-ratios along action positions.

\paragraph{Visual token groups.}
Motus jointly generates video latents and a chunk of $p=16$ actions
using 10 Euler denoising steps. The conditioning frame defines the
observed visual group $\mathcal O$, and the remaining video frames
define the imagined-future group $\mathcal F$.
We use zero-based indices within the video-token sequence, with
$L_{\mathrm{cond}}$ tokens per frame and $L_{\mathrm{video}}$ video tokens in total:
\begin{equation}
\begin{aligned}
    \mathcal O&=\{0,\ldots,L_{\mathrm{cond}}-1\},\\
    \mathcal F&=\{L_{\mathrm{cond}},\ldots,L_{\mathrm{video}}-1\}.
\end{aligned}
    \label{eq:app_visual_token_groups}
\end{equation}
The evaluated grid contains three frames of $12\times10$ tokens,
so $L_{\mathrm{cond}}=120$ and $L_{\mathrm{video}}=360$.
The conditioning frame contributes 120 observed tokens; the two remaining
frames contribute 240 imagined-future tokens.
Averaging within each group in main-paper Eq.~\ref{eq:attention_density} accounts for the different numbers of observed and imagined visual tokens.

\paragraph{Attention extraction.}
We extract action-query attention at the final denoising step,
compute softmax over all keys in single precision within each head,
and then average the resulting attention weights across heads.
Language, robot-state, action, and register keys remain in the softmax
normalization but are excluded from the visual groups.
For each action position, we compute mean per-token attention densities and their layer-wise log-ratio using main-paper Eqs.~\ref{eq:attention_density}--\ref{eq:relative_attention}, with $\epsilon=10^{-12}$.
Averaging these log-ratios over Transformer layers 9--28 gives the sequence used for prefix selection (main-paper Eq.~\ref{eq:attention_aggregation}).
Calibration and execution use the same layer set.
Main-paper Figure~\ref*{fig:mechanism}(c) reports the layer-wise correlations between attention densities and action position.

\subsection{Threshold and Execution Rule}
\label{app:calibration}

\paragraph{Threshold estimation.}
We set $H_{\mathrm{ref}}=12$ and estimate the threshold at the
first action beyond this reference prefix, following
main-paper Eq.~\ref{eq:calibrated_threshold}.
We collect 25 episodes for each of four demo-clean RoboTwin tasks,
namely \currentrevision{\textit{Adjust Bottle}}, \currentrevision{\textit{Open Laptop}}, \currentrevision{\textit{Place Empty Cup}}, and \currentrevision{\textit{Press Stapler}}.
During each episode, the policy executes the full predicted chunk
between observations, and we record its relative-attention sequence at
each planning decision.
\currentrevision{These 100 episodes use unseen instructions and collection seed 0,
and are kept separate from evaluation.
They yield 437 planning sequences, with multiple sequences collected within each episode.
Following main-paper Eq.~\ref{eq:calibrated_threshold}, we pool the sequences and take
the median score at action position $H_{\mathrm{ref}}+1=13$,
using one-based action indices. This gives $\tau_b=0.837765$,
which is held fixed across all RoboTwin evaluation tasks.}

\paragraph{Execution prefix.}
We apply the first-crossing rule in main-paper Eq.~\ref{eq:relative_horizon}
with $H_{\min}=1$.
The first action position whose score reaches or exceeds $\tau_b$ is
$i^\star$, giving $H_{\mathrm{hard}}=\max\{1,i^\star-1\}$.
If no crossing occurs, $H_{\mathrm{hard}}=p$ selects the full chunk.
A crossing at the first position still selects one action because $H_{\min}=1$.
At execution time, episode termination can truncate any selected prefix.

\paragraph{Reference-horizon initialization.}
For Motus, reference-horizon initialization (RHI) uses $H_{\mathrm{ws}}=12$ and $W=3$ in main-paper Eq.~\ref{eq:adaptive_horizon}.
With the planning index starting at $r=0$, it selects a 12-action prefix at decisions $r=0,1,2$, followed by attention-guided selection from $r=3$ onward.
After each prefix, a new observation conditions the next chunk if the episode continues.

WM-Horizon and the observation-only, imagination-only, and Matched Random variants share this initial schedule, then use their respective attention scores or random sampling.
The no-RHI variant applies attention-guided selection from the first planning decision.
Main-paper Table~\ref{tab:rhi_ablation} reports the initialization ablation.

\paragraph{Visual-source ablations.}
The observation-only variant selects execution horizons from observed-token attention density, while the imagination-only variant uses imagined-token attention density.
\currentrevision{Each variant maps its score to an execution prefix using its associated threshold.
With RHI shared across variants, the comparison examines how the visual
source used for subsequent horizon selection affects task completion.}

\section{Cosmos-Policy Implementation}
\label{app:cosmos}

\subsection{Action-Token Alignment}
We use the public \currentrevision{\textit{Cosmos-Policy-RoboCasa-Predict2-2B}} checkpoint~\cite{kim2026cosmos}.
All model weights remain frozen during our evaluation.

The policy takes a task instruction, two third-person RGB views, one wrist RGB view,
and a nine-dimensional proprioceptive state. It generates a $32\times7$ action chunk
alongside future visual, proprioceptive, and value predictions.
The seven action dimensions specify six-dimensional end-effector control and a gripper command.

Cosmos-Policy encodes actions and observations within latent frames.
We identify observed and future visual keys from their frame assignments.
Action-step query groups are obtained through the tokenizer's patch/unpatch geometry,
which maps each action timestep to its contributing query tokens.
This alignment yields one layer-averaged relative per-token attention density per action step.

\subsection{Attention Extraction}
For action step $i$, let $\mathcal Q_i$ denote its query-token group.
We suppress the current planning state $s$ in this section's attention notation.
At layer $l$, query and key representations from the current inference pass
give head-averaged attention weights:
\begin{equation}
\begin{aligned}
 u_{qj}^{(l,a)}&=\langle Q_q^{(l,a)},K_j^{(l,a)}\rangle/\sqrt{d},\\
 \alpha_{qj}^{(l)}&=\frac{1}{M}\sum_{a=1}^{M}
 \frac{\exp(u_{qj}^{(l,a)})}{\sum_k\exp(u_{qk}^{(l,a)})}.
\end{aligned}
\label{eq:cosmos_attention}
\end{equation}
Here, $a$ indexes the $M$ attention heads and $d$ is the head dimension.
Each denominator includes all keys within that head, before head averaging.
The observed-token attention density is the mean over the queries associated with action step $i$ and over observed visual keys:
\begin{equation}
C_i^{(l)}=
\frac{1}{|\mathcal Q_i|\,|\mathcal O|}
\sum_{q\in\mathcal Q_i}\sum_{j\in\mathcal O}\alpha_{qj}^{(l)},
\label{eq:cosmos_density}
\end{equation}
The imagined-token attention density $F_i^{(l)}$ is defined analogously over imagined-future visual keys $\mathcal F$. Head averaging precedes each layer-wise log-ratio. Averaging those log-ratios gives the relative-attention sequence:
\begin{equation}
\bar D_i=\frac{1}{|\mathcal L_b|}\sum_{l\in\mathcal L_b}
\log\frac{F_i^{(l)}+\epsilon}{C_i^{(l)}+\epsilon}.
\label{eq:cosmos_profile}
\end{equation}
At the last action-denoising call, we reconstruct query--key attention from the current inference pass and aggregate the captured layers using the group reductions above.
We retain grouped statistics rather than the full attention matrix, with no additional candidate rollouts.
Table~\ref{tab:cosmos_configuration} lists the numerical stabilizer and inference settings.

\subsection{\texorpdfstring{\currentrevision{Unified Horizon Selection}}{Unified Horizon Selection}}
\label{app:soft_prefix}
Motus and Cosmos-Policy use different token representations but both yield an action-indexed relative-attention sequence.
We express hard and soft prefix selection using the cumulative maximum, which records whether the threshold has been reached at or before each action position:
\begin{equation}
\widetilde D_i=\max_{1\leq j\leq i}\bar D_j.
\label{eq:prefix_envelope}
\end{equation}
\paragraph{\currentrevision{Discrete formulation for Motus.}}
A position belongs to the hard prefix while its cumulative score remains below the threshold:
\begin{equation}
h_{\mathrm{hard}}=\sum_{i=1}^{p}\mathbf 1[\widetilde D_i<\tau_b].
\label{eq:hard_prefix_count}
\end{equation}
If the first crossing occurs at $i^\star$, then $h_{\mathrm{hard}}=i^\star-1$, matching main-paper Eq.~\ref{eq:relative_horizon} before minimum-length clipping.
If no crossing occurs, $h_{\mathrm{hard}}=p$.
This equivalence also holds for nonmonotonic relative-attention sequences.

\begin{table}[t]
\centering
\caption{Cosmos-Policy settings on RoboCasa. RHI precedes attention-guided execution.}
\label{tab:cosmos_configuration}
\small
\setlength{\tabcolsep}{4pt}
\begin{tabular*}{\linewidth}{@{\extracolsep{\fill}}ll@{}}
\toprule
\currentrevision{\textbf{Parameter}} & \textbf{Value}\\
\midrule
\currentrevision{Prediction horizon} & 32 actions\\
Action dimension & 7\\
Cameras & \currentrevision{3}\\
Image resolution & $224\times224$\\
\currentrevision{Denoising steps} & 5\\
\currentrevision{Stability constant $\epsilon$} & $10^{-6}$\\
\currentrevision{Attention threshold $\tau_b$} & $-0.18$\\
\currentrevision{Temperature $T$} & $0.03$\\
\currentrevision{RHI execution horizon} & \currentrevision{16 actions}\\
\currentrevision{RHI planning decisions} & \currentrevision{1}\\
\bottomrule
\end{tabular*}
\end{table}

\paragraph{\currentrevision{Continuous relaxation for Cosmos-Policy.}}
For Cosmos-Policy, sigmoid weights relax the binary prefix memberships; their sum estimates the prefix length:
\begin{equation}
\begin{aligned}
w_i(T)&=\sigma\!\left(\frac{\tau_b-\widetilde D_i}{T}\right),\\
h_{\mathrm{soft}}(T)&=\sum_{i=1}^{p}w_i(T),\qquad T>0,
\end{aligned}
\label{eq:soft_prefix_count}
\end{equation}
where $\sigma(x)=(1+e^{-x})^{-1}$.
If $\widetilde D_i\ne\tau_b$ for every $i$,
\begin{equation}
\lim_{T\rightarrow0^+}h_{\mathrm{soft}}(T)=h_{\mathrm{hard}}.
\label{eq:soft_prefix_limit}
\end{equation}
At equality, the sigmoid assigns weight $1/2$, whereas hard selection excludes the position.
Away from equality, each weight converges to the corresponding indicator as $T\to0^+$, giving Eq.~\ref{eq:soft_prefix_limit}.

The selected execution horizon after initialization is
\begin{equation}
H_{\mathrm{rel}}=
\begin{cases}
p,&\max_i\bar D_i<\tau_b,\\
\operatorname{clip}\!\left(\lfloor h_\rho+\tfrac12\rfloor,H_{\min},p\right),
&\text{otherwise},
\end{cases}
\label{eq:prefix_horizon_both}
\end{equation}
Here, $h_\rho$ denotes $h_{\mathrm{hard}}$ for Motus and
$h_{\mathrm{soft}}(T)$ for Cosmos-Policy, with $1\leq H_{\min}\leq p$.
We use $\operatorname{clip}(x,a,b)=\min\{b,\max\{a,x\}\}$.
The hard count is already integer-valued; the soft count is rounded to the
nearest integer, with half-integers rounded upward.
The no-crossing branch selects the full chunk for both estimators.
RHI uses $H_{\mathrm{ws}}$ before attention-guided selection (main-paper Eq.~\ref{eq:adaptive_horizon}).

\currentrevision{For Cosmos-Policy, $W=1$ and $H_{\mathrm{ws}}=16$.
RHI selects 16 actions at $r=0$; decisions $r\geq1$ use the continuous estimator.
The threshold is shared across all eight tasks, with $\tau_b=-0.18$ and $T=0.03$.
After initialization, sigmoid weights are summed over the 32 predicted action positions, then rounded and clipped to obtain the execution length.
If no threshold crossing occurs, the full 32-action chunk is selected.
The selected prefix is executed without modifying its actions.
Table~\ref{tab:cosmos_configuration} lists the attention extraction and execution settings.}

\section{Experimental Setup}
\label{app:setup}

\subsection{Baselines}
\label{app:baselines}

We compare WM-Horizon with fixed-horizon execution, Random Horizon, and AutoHorizon~\cite{wang2026autohorizon}.
All Motus-based RoboTwin methods use the same frozen \textit{Motus\_robotwin2} checkpoint with a prediction horizon of 16 actions.
AutoHorizon was developed for vision-language-action policies; we apply its published horizon-selection procedure to Motus using action self-attention.
WM-Horizon instead compares observed-token and imagined-token mean per-token attention densities through their log-ratio.
Fixed-horizon comparisons use $H\in\{4,8,12,16\}$ as specified for each experiment, while Random Horizon samples an execution length at
each planning decision, independently of the current observation, predicted chunk,
and internal attention. This benchmark baseline is distinct from the
distribution-matched control below.

\paragraph{\currentrevision{Matched Random.}}
The Matched Random control tests whether selecting an execution length for the current chunk improves performance over sampling from WM-Horizon's task-specific horizon distribution.
For this ablation, each post-initialization execution
horizon is sampled from a frozen task-specific empirical distribution
$P_{\mathrm{WMH}}(H\mid k)$, where $k$ denotes the current task.
Each distribution is constructed from WM-Horizon-selected horizons $H$
for that task and fixed before evaluation. Sampling uses selected horizons
rather than actual action counts truncated by episode termination. The sampled horizon is independent of
the current observation, action chunk, and attention signal. \currentrevision{Matched Random shares the RHI schedule used by the
attention-based ablations.}

Table~\ref{tab:app_baseline_summary} summarizes the decision signals
and execution strategies. All signal ablations use the same reference-horizon
initialization and differ in how they select subsequent execution lengths. The source ablations assess the value of comparing observed and imagined visual attention, while Matched Random tests whether horizon selection benefits from its correspondence with the current chunk.

\begin{table}[t]
\centering
\caption{Execution horizon selection strategies evaluated on RoboTwin.}
\label{tab:app_baseline_summary}
\small
\setlength{\tabcolsep}{4pt}
\renewcommand{\arraystretch}{1.12}
\hyphenpenalty=10000
\exhyphenpenalty=10000
\begin{tabular}{@{}p{0.28\linewidth}p{0.30\linewidth}p{0.35\linewidth}@{}}
\toprule
\raggedright \textbf{Method} & \raggedright \textbf{Selection signal} & \raggedright \textbf{Selection rule}\tabularnewline
\midrule
\raggedright Fixed $H$ & \raggedright Preset horizon & \raggedright Execute $H$ actions\tabularnewline
\midrule
\raggedright Random Horizon & \raggedright Random sampling & \raggedright Sample a horizon at each planning decision\tabularnewline
\midrule
\raggedright AutoHorizon~\cite{wang2026autohorizon} & \raggedright Action self-attention & \raggedright Use action self-attention to select a horizon\tabularnewline
\midrule
\raggedright Matched Random & \raggedright Frozen task-specific WMH horizon distribution & \raggedright Sample independently from the task marginal\tabularnewline
\midrule
\raggedright WM-Horizon (Ours) & \raggedright Relative per-token attention density & \raggedright Select a prefix from the calibrated threshold\tabularnewline
\bottomrule
\end{tabular}
\end{table}

\subsection{Benchmarks}
\label{app:evaluation}

The complete RoboTwin~\cite{chen2025robotwin2} evaluation covers all 50 tasks in
Table~\ref{tab:robotwin_full50}, using a 16-action prediction horizon.
Main-paper Table~\ref{tab:robotwin_main} reports evaluation over three seeds on 15 representative demo-clean tasks,
with 100 rollouts per task and seed.
Main-paper Table~\ref{tab:ood_robotwin} additionally reports the 15-task comparison
under demo-randomized scene conditions.
Main-paper Table~\ref{tab:efficiency} evaluates a seven-task subset for replanning efficiency.
The three-seed summaries apply to the representative 15-task comparison.

We evaluate Cosmos-Policy on eight RoboCasa~\cite{nasiriany2024robocasa} tasks with a 32-action prediction horizon.
In main-paper Table~\ref{tab:cosmos_robocasa}, fixed horizons $H\in\{8,16,32\}$ use 50 episodes per task; WMH uses 100.
Both SR and Calls/Episode use each method's evaluation set, and the final row averages tasks equally.

\subsection{Evaluation Metrics}
\label{app:metric_accounting}
We report task success and the number of policy invocations per episode.
For episode $e$, let $y_e\in\{0,1\}$ indicate task success, $C_e$ count policy invocations,
and $n_{e,r}$ count actions actually executed from invocation $r$.
Over the evaluated episode set $\mathcal E$, let $\bar C$ denote Calls/Episode.
Success rate and Calls/Episode are defined as
\begin{equation}
\begin{gathered}
\mathrm{SR}=\frac{100}{|\mathcal E|}\sum_{e\in\mathcal E}y_e,\\
\bar C=\frac{1}{|\mathcal E|}\sum_{e\in\mathcal E}C_e.
\end{gathered}
\label{eq:episode_metrics}
\end{equation}
The actual episode action total is $N_e=\sum_{r=1}^{C_e}n_{e,r}$, with $0\leq n_{e,r}\leq H_{e,r}\leq p$.
Here, $r$ enumerates invocations within an episode for metric accounting.
SR measures task completion. Calls/Episode counts policy planning requests,
including the initial request. Subsequent requests update the chunk from a fresh observation.
Denoising iterations within a policy request contribute to that request rather than separate planning calls.
Calls/Episode measures invocation frequency; it does not by itself measure wall-clock runtime.
Task-average results aggregate the corresponding per-task metrics.

For real-world experiments, Calls/Success averages policy invocations over successful trials, including the initial request.
The action total $N_e$ includes any final prefix truncated by episode termination.
Mean Executed H summarizes the actual prefix lengths $n_{e,r}$
per planning decision, including the final prefix when termination interrupts execution.
It therefore differs from the selected horizon $H_{e,r}$ when a prefix is truncated.
Prediction horizon $p$ specifies generated actions, $H_{e,r}$ specifies the
intended prefix, and $N_e$ sums actual execution across the episode.

\paragraph{Motus action sampling.}
For each policy invocation, we determine the sampling seed through
a fixed mapping $s_{\mathrm{sample}}=g(s_{\mathrm{env}},k)$,
where $s_{\mathrm{env}}$ is the environment seed and $k$ is the planning index.
The same mapping $g$ is used across execution strategies, and $k$ resets
at the start of each episode. This aligns sampling seeds at matching planning
indices, although different execution decisions can lead to different visited states.

\section{Additional Results}
\label{app:additional}

\subsection{Full 50-Task Results on RoboTwin}
\label{app:full_robotwin}
We extend the RoboTwin evaluation to all 50 tasks using the same frozen policy and a 16-action prediction horizon (Table~\ref{tab:robotwin_full50}).
WM-Horizon achieves 88.74\% average success, exceeding both Fixed-16 and Random Horizon by 1.20 percentage points.
This expanded evaluation establishes an overall advantage for adaptive execution across the complete benchmark.
Both WM-Horizon variants, with and without RHI, outperform the fixed and random horizon baselines on average, supporting the utility of attention-guided selection throughout execution.

\begin{table*}[p]
\centering
\caption{Success rates (\%) across all 50 RoboTwin tasks using a frozen Motus policy with a 16-action prediction horizon. WMH w/o RHI uses adaptive selection from the first planning decision. The final row reports the unweighted task average. Bold indicates the best evaluated result, including ties. Arrows show percentage-point gains over Fixed-16.}
\label{tab:robotwin_full50}
\footnotesize
\setlength{\tabcolsep}{4pt}
\renewcommand{\arraystretch}{1.0}
\begin{tabular*}{\textwidth}{@{\extracolsep{\fill}}l c @{\hspace{14pt}} ccccc@{}}
\toprule
\textbf{Task} & \textbf{Baseline} & \textbf{Fixed-16} & \textbf{Fixed-12} & \textbf{Random Horizon} & \textbf{WMH w/o RHI} & \textbf{WMH}\\
\midrule
Adjust Bottle & 89.00 & 86.00 & 90.00 & 81.00 & 72.00 & \textbf{92.00}\\
Beat Block Hammer & 95.00 & 93.00 & 97.00 & 93.00 & 90.00 & \textbf{99.00}\\
Blocks Ranking RGB & 99.00 & \textbf{99.00} & 98.00 & \textbf{99.00} & 96.00 & 94.00\\
Blocks Ranking Size & 75.00 & 68.00 & 73.00 & 77.00 & \textbf{81.00} & 74.00\\
Click Alarmclock & 100.00 & \textbf{100.00} & \textbf{100.00} & \textbf{100.00} & \textbf{100.00} & \textbf{100.00}\\
Click Bell & 100.00 & \textbf{100.00} & \textbf{100.00} & \textbf{100.00} & \textbf{100.00} & \textbf{100.00}\\
Dump Bin Bigbin & 95.00 & \textbf{96.00} & \textbf{96.00} & \textbf{96.00} & \textbf{96.00} & 95.00\\
Grab Roller & 100.00 & \textbf{100.00} & \textbf{100.00} & \textbf{100.00} & 99.00 & \textbf{100.00}\\
Handover Block & 86.00 & 78.00 & 84.00 & 79.00 & 82.00 & \textbf{88.00}\\
Handover Mic & 78.00 & 78.00 & \textbf{81.00} & 69.00 & 78.00 & 73.00\\
Hanging Mug & 38.00 & \textbf{32.00} & 24.00 & \textbf{32.00} & 19.00 & 18.00\\
Lift Pot & 96.00 & 97.00 & 99.00 & 98.00 & \textbf{100.00} & 99.00\\
Move Can Pot & 34.00 & 35.00 & 84.00 & 93.00 & \textbf{96.00} & 91.00\\
Move Pillbottle Pad & 93.00 & 95.00 & 92.00 & \textbf{98.00} & 97.00 & 95.00\\
Move Playingcard Away & 100.00 & 96.00 & 93.00 & \textbf{98.00} & 96.00 & \textbf{98.00}\\
Move Stapler Pad & 83.00 & 80.00 & 63.00 & 66.00 & \textbf{86.00} & \textbf{86.00}\\
Open Laptop & 95.00 & 94.00 & \textbf{95.00} & 94.00 & \textbf{95.00} & 94.00\\
Open Microwave & 95.00 & \textbf{98.00} & 93.00 & 83.00 & 86.00 & 91.00\\
Pick Diverse Bottles & 90.00 & 78.00 & \textbf{88.00} & 81.00 & 85.00 & \textbf{88.00}\\
Pick Dual Bottles & 96.00 & 86.00 & \textbf{98.00} & 97.00 & 96.00 & \textbf{98.00}\\
Place A2B Left & 88.00 & 87.00 & \textbf{91.00} & \textbf{91.00} & \textbf{91.00} & \textbf{91.00}\\
Place A2B Right & 91.00 & 85.00 & 86.00 & 90.00 & \textbf{92.00} & 91.00\\
Place Bread Basket & 91.00 & 91.00 & \textbf{97.00} & \textbf{97.00} & 96.00 & 96.00\\
Place Bread Skillet & 86.00 & 89.00 & 93.00 & 86.00 & \textbf{94.00} & \textbf{94.00}\\
Place Burger Fries & 98.00 & 98.00 & 94.00 & \textbf{99.00} & 96.00 & 92.00\\
Place Can Basket & 81.00 & 84.00 & 53.00 & 73.00 & \textbf{85.00} & 76.00\\
Place Cans Plasticbox & 98.00 & 99.00 & 97.00 & 98.00 & 99.00 & \textbf{100.00}\\
Place Container Plate & 98.00 & \textbf{98.00} & \textbf{98.00} & \textbf{98.00} & \textbf{98.00} & \textbf{98.00}\\
Place Dual Shoes & 93.00 & 90.00 & 96.00 & 95.00 & \textbf{97.00} & 92.00\\
Place Empty Cup & 99.00 & 98.00 & 99.00 & 98.00 & 98.00 & \textbf{100.00}\\
Place Fan & 91.00 & \textbf{91.00} & 80.00 & 81.00 & 89.00 & 90.00\\
Place Mouse Pad & 66.00 & 62.00 & 72.00 & 75.00 & \textbf{91.00} & 89.00\\
Place Object Basket & 81.00 & 83.00 & \textbf{92.00} & 89.00 & 86.00 & 85.00\\
Place Object Scale & 88.00 & 88.00 & 87.00 & 93.00 & 93.00 & \textbf{95.00}\\
Place Object Stand & 98.00 & 95.00 & \textbf{99.00} & \textbf{99.00} & 95.00 & 97.00\\
Place Phone Stand & 87.00 & \textbf{88.00} & 79.00 & 82.00 & 87.00 & 87.00\\
Place Shoe & 99.00 & 99.00 & \textbf{100.00} & 98.00 & \textbf{100.00} & \textbf{100.00}\\
Press Stapler & 93.00 & 96.00 & 96.00 & \textbf{99.00} & 97.00 & 96.00\\
Put Bottles Dustbin & 81.00 & 90.00 & 94.00 & 89.00 & 95.00 & \textbf{96.00}\\
Put Object Cabinet & 88.00 & 64.00 & 56.00 & 58.00 & 64.00 & \textbf{65.00}\\
Rotate QRcode & 89.00 & \textbf{88.00} & 27.00 & 55.00 & 51.00 & 54.00\\
Scan Object & 67.00 & \textbf{66.00} & 49.00 & 57.00 & 47.00 & 37.00\\
Shake Bottle Horizontally & 100.00 & \textbf{100.00} & \textbf{100.00} & \textbf{100.00} & \textbf{100.00} & \textbf{100.00}\\
Shake Bottle & 100.00 & \textbf{100.00} & \textbf{100.00} & \textbf{100.00} & \textbf{100.00} & \textbf{100.00}\\
Stack Blocks Three & 91.00 & \textbf{96.00} & 88.00 & 88.00 & 92.00 & 91.00\\
Stack Blocks Two & 100.00 & \textbf{100.00} & \textbf{100.00} & \textbf{100.00} & \textbf{100.00} & 99.00\\
Stack Bowls Three & 79.00 & \textbf{89.00} & 85.00 & 85.00 & 85.00 & 86.00\\
Stack Bowls Two & 98.00 & \textbf{100.00} & 96.00 & 98.00 & 99.00 & 98.00\\
Stamp Seal & 93.00 & 90.00 & 83.00 & \textbf{93.00} & 88.00 & 91.00\\
Turn Switch & 84.00 & \textbf{84.00} & 80.00 & 79.00 & 81.00 & 78.00\\
\midrule
\textbf{Average} & 88.66 & 87.54 & 86.30 & 87.54 & 88.72 {\color[rgb]{0.70,0.10,0.10}($\uparrow$\,1.18)} & \textbf{88.74} {\color[rgb]{0.70,0.10,0.10}($\uparrow$\,1.20)}\\
\bottomrule
\end{tabular*}\end{table*}

\subsection{Signal Ablations}
\label{app:quantitative}
The source ablations in main-paper Table~\ref{tab:signal_ablation} assess whether the two visual attention densities are more useful together than separately.
Imagination-only selection outperforms observation-only selection, while relative attention improves success over both with fewer policy invocations.
This comparison supports using observed visual attention as context for interpreting attention to imagined futures.

Matched Random addresses the complementary role of conditioning horizon selection on the current chunk.
It retains the task-specific distribution of WM-Horizon-selected horizons but samples independently of the current attention sequence.
WM-Horizon achieves higher success with fewer invocations despite a slightly shorter mean executed prefix.
The result supports selecting horizons from the current sequence beyond matching their marginal distribution.
Section~\ref{app:trajectories} provides successful and failed RoboTwin examples.

\subsection{Task-Level Results on RoboCasa}
\label{app:mechanism}
The Cosmos-Policy results in main-paper Table~\ref{tab:cosmos_robocasa} illustrate how the balance between feedback and uninterrupted execution varies across tasks.
WM-Horizon outperforms both Fixed-16 and Fixed-32 on \textit{TurnOnSinkFaucet}, whereas fixed execution performs better on \textit{CoffeeServeMug}.
Together with the overall improvement on RoboCasa, these outcomes motivate execution horizon selection that accounts for the differing demands of manipulation tasks.

\section{Execution-Horizon Analysis}
\label{app:theory}
\currentrevision{We formalize the execution-length trade-off motivating WM-Horizon using an illustrative loss model.
Under a linear growth assumption, the analysis relates replanning cost to the additional loss
incurred while executing without a new observation, and derives the
continuous optimum together with its feasible integer solution.}

\paragraph{Loss model.}
For a planning state $s$ and an integer execution length
$h\in\{1,\ldots,p\}$, consider the average loss per action before a new observation:
\begin{equation}
    \mathcal{L}(h\mid s)
    =
    \frac{c_s}{h}
    +
    \frac{1}{h}
    \sum_{i=1}^{h}
    \delta_i^{\mathrm{img}}(s),
    \label{eq:app_horizon_loss}
\end{equation}
where $c_s>0$ is the cost of a policy invocation and chunk transition,
expressed in control-loss units, and
$\delta_i^{\mathrm{img}}(s)$ is the additional loss incurred by
executing the $i$-th action without a new observation.

We assume that the imagined-continuation loss grows linearly with
action position:
\begin{equation}
    \delta_i^{\mathrm{img}}(s)=\beta_s i,
    \qquad \beta_s\geq 0,
    \label{eq:app_linear_loss}
\end{equation}
where $\beta_s$ controls the state-dependent growth rate.
Substitution gives
\begin{equation}
    \mathcal{L}(h\mid s)=\frac{c_s}{h}+\frac{\beta_s(h+1)}{2}.
    \label{eq:app_horizon_objective}
\end{equation}
For the continuous relaxation with $\beta_s>0$, the derivative vanishes
at $h=\sqrt{2c_s/\beta_s}$.
The second derivative, $2c_s/h^3$, is positive, yielding a unique continuous minimizer.
Restricting the solution to the prediction range $[1,p]$ gives
\begin{equation}
    \tilde h_s
    =
    \operatorname{clip}
    \left(
    \sqrt{\frac{2c_s}{\beta_s}},1,p
    \right).
    \label{eq:app_continuous_horizon}
\end{equation}

In practice, the execution horizon is an integer in
$\mathcal{H}=\{1,\ldots,p\}$. Since the objective is convex, an
integer minimizer is obtained by evaluating the feasible integers
adjacent to the continuous optimum:
\begin{equation}
    h_s^{\mathrm{int}}
    \in
    \operatorname*{arg\,min}_{h\in
    \{\lfloor\tilde h_s\rfloor,
      \lceil\tilde h_s\rceil\}\cap\mathcal{H}}
    \mathcal{L}(h\mid s).
    \label{eq:app_integer_horizon}
\end{equation}
When $\beta_s=0$, the objective decreases with $h$, and the full
prediction horizon $p$ minimizes the loss.

This illustrative model assumes the form of continuation loss; it does not estimate that loss from attention.
It shows how the optimal execution horizon depends
on the balance between replanning cost and imagined-continuation
loss. WM-Horizon uses relative attention as a practical signal for
horizon selection, without explicitly estimating $c_s$ or $\beta_s$.
Higher replanning cost favors longer prefixes, while faster loss growth favors shorter ones.

\section{Real-World Experiments}
\label{app:realworld}

\begin{figure}[t]
\centering
\includegraphics[width=\linewidth]{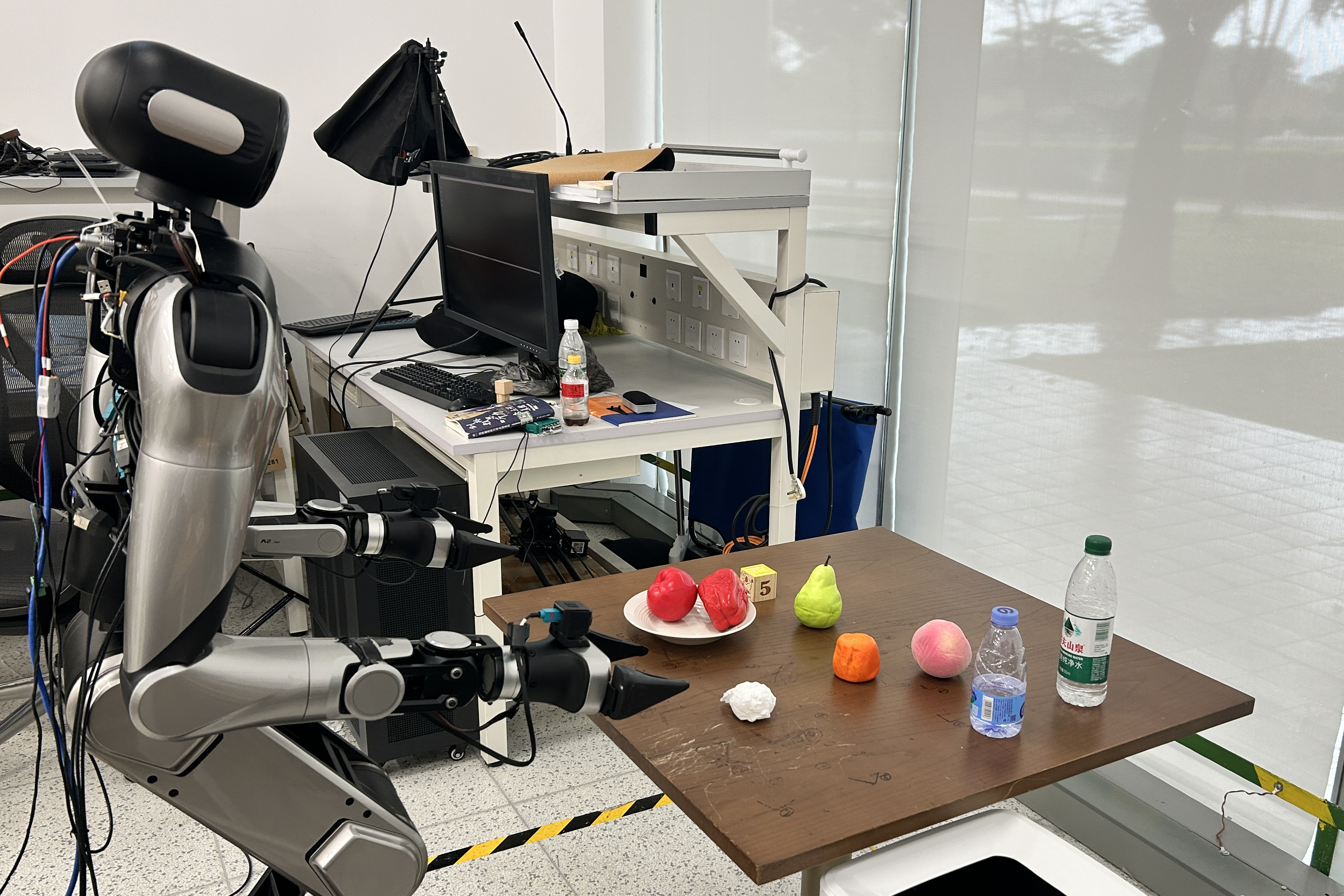}
\caption{Real-world experimental setup with the Galaxea R1 Pro dual-arm robot and tabletop manipulation workspace.}
\label{fig:app_realworld_setup}
\end{figure}

\subsection{Real-World Dataset and Task Composition}
\label{app:realworld_data}
We collect 490 successful demonstrations across seven tasks using the Galaxea R1 Pro dual-arm robot, comprising 96,923 frames recorded at 20\,Hz.
We split the data by episode, reserving two episodes per task for validation and using the remaining 476 episodes for training.
Table~\ref{tab:app_realworld_tasks} gives the task composition and the 14-episode validation split.
A shared policy is jointly trained on all seven tasks in
Table~\ref{tab:app_realworld_tasks}. Robot evaluation covers peach pick-and-place, paper-ball disposal, and plastic bottle disposal.

\begin{table}[H]
\centering
\caption{Real-world demonstration composition. Splits are defined at the episode level.}
\label{tab:app_realworld_tasks}
\small
\setlength{\tabcolsep}{3pt}
\begin{tabular*}{\linewidth}{@{\extracolsep{\fill}}lrrr@{}}
\toprule
\textbf{Task} & \textbf{Total} & \textbf{Train} & \textbf{Val.}\\
\midrule
Block pick-and-place & 71 & 69 & 2\\
Paper-ball disposal & 71 & 69 & 2\\
Apple pick-and-place & 70 & 68 & 2\\
Peach pick-and-place & 70 & 68 & 2\\
Soda-can disposal & 70 & 68 & 2\\
Orange pick-and-place & 69 & 67 & 2\\
Plastic bottle disposal & 69 & 67 & 2\\
\midrule
\textbf{Total} & \textbf{490} & \textbf{476} & \textbf{14}\\
\bottomrule
\end{tabular*}
\end{table}

\subsection{Policy Architecture and Training}
\label{app:realworld_training}
We fine-tune the official Motus Stage-2 pretrained checkpoint~\cite{bi2025motus} jointly on the seven R1 Pro tasks to obtain a shared manipulation policy.
Training updates the WAN video model, action expert, and non-VLM understanding expert, while keeping the VLM and VAE fixed.
The objective combines video and action losses with equal weights.

The policy represents both robot states and actions in 20 dimensions to accommodate torso, arm, and gripper control, as detailed in Section~\ref{app:realworld_representation}.
We use the checkpoint at 30k training steps for all three execution strategies.
Table~\ref{tab:app_realworld_training} summarizes the training settings.
WM-Horizon selects execution horizons using this shared policy without further fine-tuning.

\begin{table}[H]
\centering
\caption{R1 Pro policy training configuration. Training uses six GPUs with one sample per GPU.}
\label{tab:app_realworld_training}
\small
\setlength{\tabcolsep}{3pt}
\begin{tabular}{@{}p{0.39\linewidth}p{0.56\linewidth}@{}}
\toprule
\textbf{Setting} & \textbf{Value}\\
\midrule
Initialization & Official Motus Stage-2 checkpoint\\
Training type & Multi-task supervised fine-tuning\\
Trainable components & WAN, action expert, non-VLM understanding expert\\
Frozen component & VLM\\
Excluded component & VAE\\
Video loss weight & 1.0\\
Action loss weight & 1.0\\
Optimizer & AdamW, $\beta=(0.9,0.95)$\\
Weight decay & 0.01\\
Initial learning rate & $5\times10^{-5}$\\
Deployed learning rate & $2.74\times10^{-5}$\\
Scheduler & Custom linear; 200 warmup steps\\
Scheduler cycle & 40,000 steps\\
$f_{\max}$ & 0.99\\
$f_{\min}$ & 0.4\\
Gradient clipping & 0.5\\
Global batch size & 6\\
GPU count & 6\\
Training budget & 40k steps\\
Evaluation checkpoint & 30k steps\\
Precision & AMP; WAN and VLM in BF16\\
EMA & Disabled\\
DataLoader workers & 4\\
Image augmentation & Disabled\\
\bottomrule
\end{tabular}
\end{table}

\subsection{Data Representation and Preprocessing}
\label{app:realworld_representation}
\paragraph{Visual observations and prediction.}
Three RGB cameras provide head, left-wrist, and right-wrist views at
$640\times480$ resolution. The head view occupies the upper part of the
composite image, with the left and right wrist views below it. The
composite is resized to $384\times320$ (height $\times$ width), without
image augmentation. The checkpoint specifies eight future video frames,
a video--action frequency ratio of six, and a global downsampling rate
of one, giving a prediction horizon of 48 actions at 20\,Hz.

\paragraph{State and action.}
Both representations have 20 dimensions, ordered as four torso joints,
seven left-arm joints, left-gripper width, seven right-arm joints, and
right-gripper width. Actions specify absolute joint targets for the torso
and arms and absolute gripper widths. Recorded gripper widths range
from 0 to 85\,mm. State and action are min--max normalized to $[0,1]$
using the corresponding normalization statistics.

\subsection{Robot Deployment and Execution}
\label{app:realworld_deployment}
Policy inference runs on an NVIDIA L40 GPU connected to a robot workstation equipped with an NVIDIA RTX 3090 GPU.
Fixed-16, Fixed-32, and WM-Horizon share the policy checkpoint, normalization statistics, visual observations, and absolute action representation.
Each invocation predicts 48 actions, of which the robot executes a prefix of length $H_t$ before obtaining a new observation.

Actions are issued at 20\,Hz through a 50\,Hz whole-body controller that maintains the current joint target between action updates.
WM-Horizon selects the prefix on the inference server and returns it for execution.
Once the prefix is completed, the policy generates the next chunk from updated visual feedback.

\paragraph{Evaluation.}
We compare the three execution strategies on \textit{peach pick-and-place}, \textit{paper-ball disposal}, and \textit{plastic bottle disposal}.
Each strategy is evaluated in 20 trials per task, for 60 trials in total.
Trials end upon task completion or after 500 executed policy actions and are conducted separately from demonstration collection.

Main-paper Table~\ref{tab:realworld_results} reports task success and policy invocation counts.
Calls/Episode averages invocations over all trials, while Calls/Success averages them over successful trials, both including the initial planning request.
Across all three tasks, WM-Horizon achieves the highest success and the lowest Calls/Episode.
Among successful trials, it requires fewer invocations than Fixed-16 and more than Fixed-32.
These metrics characterize the balance between task completion and the frequency of visual feedback.

\subsection{Real-World WM-Horizon Calibration}
\label{app:realworld_calibration}
Table~\ref{tab:app_realworld_calibration} gives the R1 Pro deployment
configuration. The threshold is calibrated in the real-world data domain
from the median relative-attention score $\bar D$ at the recorded
reference index 32. RHI uses a fixed 32-action prefix for the first three
replanning decisions of each episode, followed by adaptive selection
with a minimum horizon of 16 actions.

\begin{table}[H]
\centering
\caption{WM-Horizon calibration and execution settings for the R1 Pro experiments. RHI applies a fixed execution horizon at the start of each episode, followed by attention-guided prefix selection with the specified minimum horizon.}
\label{tab:app_realworld_calibration}
\small
\setlength{\tabcolsep}{3pt}
\begin{tabular*}{\linewidth}{@{\extracolsep{\fill}}lc@{}}
\toprule
\textbf{Parameter} & \textbf{Value}\\
\midrule
Prediction horizon & 48 actions\\
Attention layers & 9--28 (20 layers)\\
Threshold $\tau$ & 0.2833\\
Minimum horizon $H_{\min}$ & 16\\
RHI horizon $H_{\mathrm{ws}}$ & 32\\
RHI decisions $W$ & 3\\
Application & Server-side truncation\\
\bottomrule
\end{tabular*}
\end{table}

\section{Comparative Execution Trajectories}
\label{app:trajectories}

We present successful and failed trajectories for Pick Diverse Bottles, Stack Blocks Three, and Place Fan, covering grasping, stacking, and object placement.
Each task compares WM-Horizon without RHI, Fixed-16, and Fixed-12, with one successful and one failed episode per strategy.
Four observations are selected at evenly spaced indices from each episode's frames, including its first and last frames.
All rows use the same image dimensions and column positions.
Frame labels report the actual environment timestep $t$ and active chunk horizon $H$.
The sixteen-slot strips show execution horizons on a common scale.

Ten of the twelve fixed-horizon episodes match the corresponding WM-Horizon seed.
The remaining two use the closest available seed with the required outcome.
WM-Horizon horizons are taken from replanning records, while fixed horizons follow their configured values.
Each row follows its own chronological progression.

\subsection{Failure Analysis}
\label{app:failure_analysis}
\begin{figure*}[p]
\centering
\includegraphics[width=\textwidth]{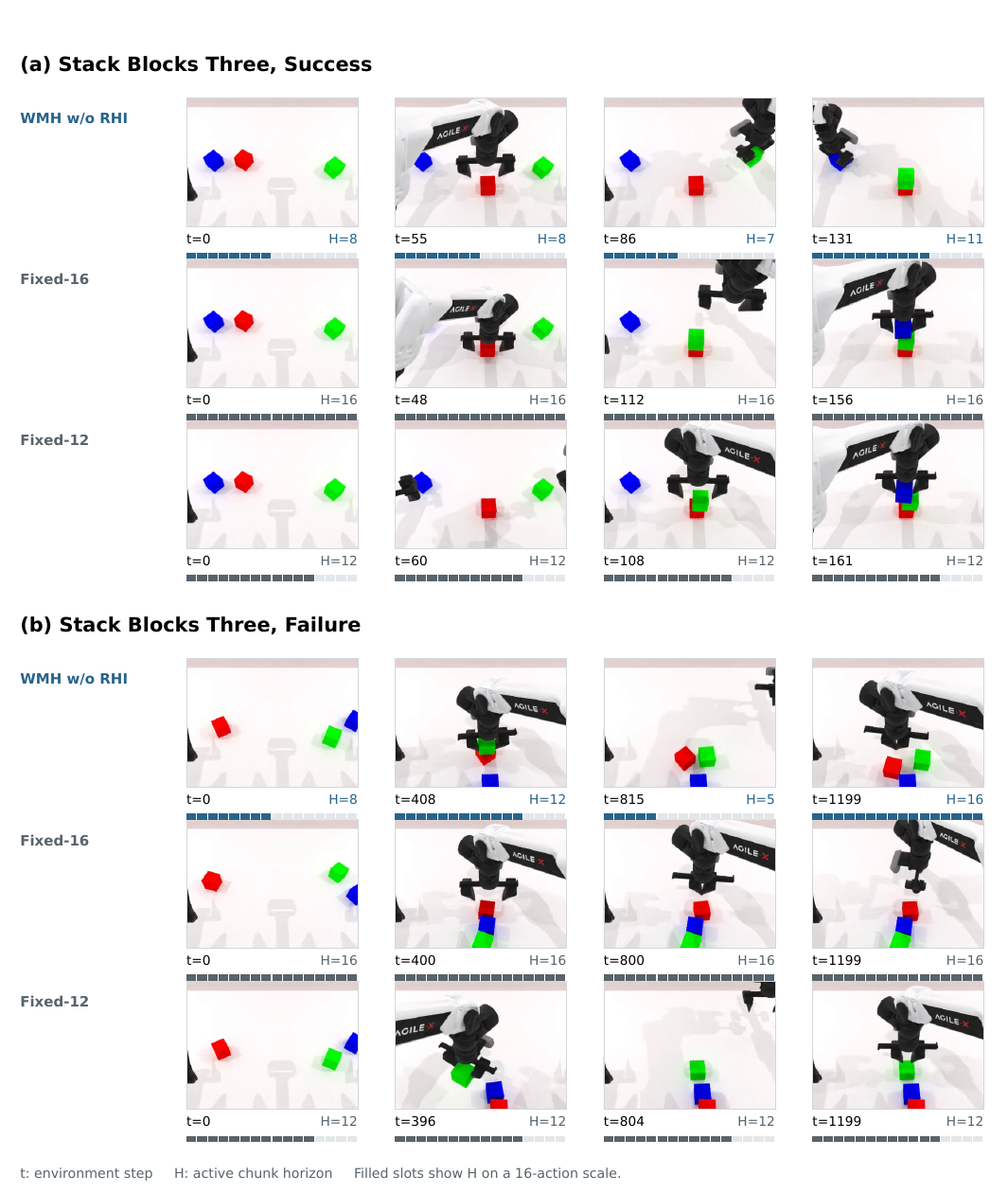}
\caption{Stack Blocks Three. Successful trajectories appear above failed trajectories. Rows compare WMH w/o RHI, Fixed-16, and Fixed-12 using four frames per trajectory. Frame labels give environment timesteps and active chunk horizons, with filled slots indicating horizon length on a 16-action scale.}
\label{fig:app_stack_comparison}
\end{figure*}

\begin{figure*}[p]
\centering
\includegraphics[width=\textwidth]{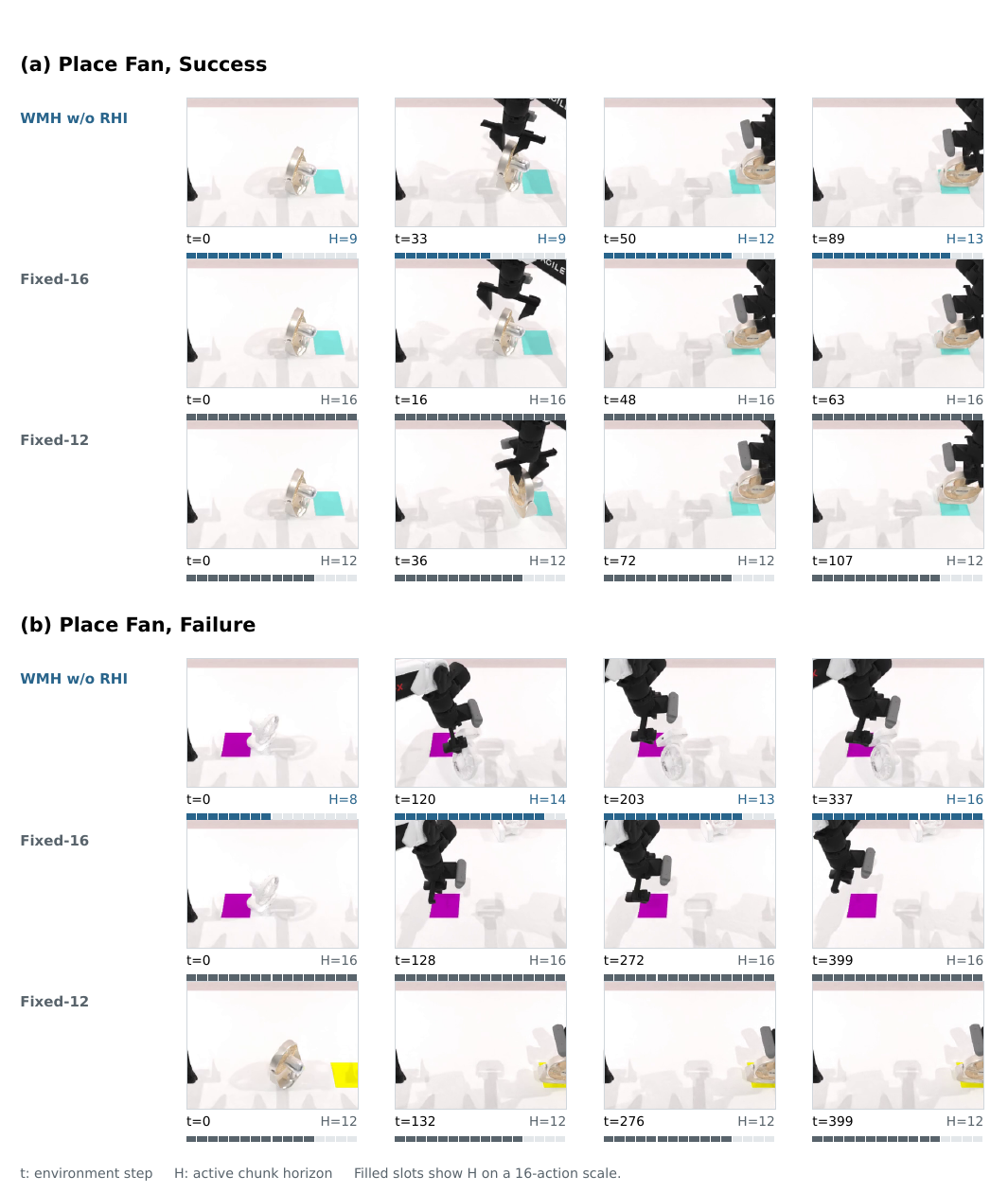}
\caption{Place Fan. Successful trajectories appear above failed trajectories. Rows compare WMH w/o RHI, Fixed-16, and Fixed-12 using four frames per trajectory. Frame labels give environment timesteps and active chunk horizons, with filled slots indicating horizon length on a 16-action scale.}
\label{fig:app_fan_comparison}
\end{figure*}

The failed episodes illustrate difficulties in completing contact and placement after the initial approach.
In \textit{Stack Blocks Three} (Fig.~\ref{fig:app_stack_comparison}), a partial stack is visible during execution, but later frames show the blocks separated.
The selected horizon varies through this episode, including a short prefix of $H=5$ when the blocks are already separated and a full prefix of $H=16$ near the end.
In \textit{Place Fan} (Fig.~\ref{fig:app_fan_comparison}), the fan remains tilted beside the target region after being lifted.
The replanning record contains consecutive full-length prefixes during the later part of this attempt, while the displayed frames show incomplete placement.
These cases exhibit both continued execution during an unresolved manipulation error and repeated observations without successful recovery.

The selected horizon determines how long an action sequence continues before new visual feedback can affect the plan.
Long prefixes during contact or precise placement can delay correction when the object deviates from the intended configuration.
The full-length prefixes in the fan episode therefore suggest a possible mismatch between continued execution and the need to reassess placement.
The stacking episode also shows that shortening the prefix after an error has developed can leave the recovery problem unresolved.
Together, these observations suggest that failures depend on both the timing of feedback and the policy's response to the resulting state.
WM-Horizon uses relative visual attention to choose an execution prefix, while recovery requires generated actions that restore a useful grasp or object configuration.
This analysis motivates incorporating visual progress and contact information into horizon selection, alongside recovery behavior for unsuccessful manipulation attempts.

\clearpage
\begin{figure*}[p]
\centering
\includegraphics[width=\textwidth]{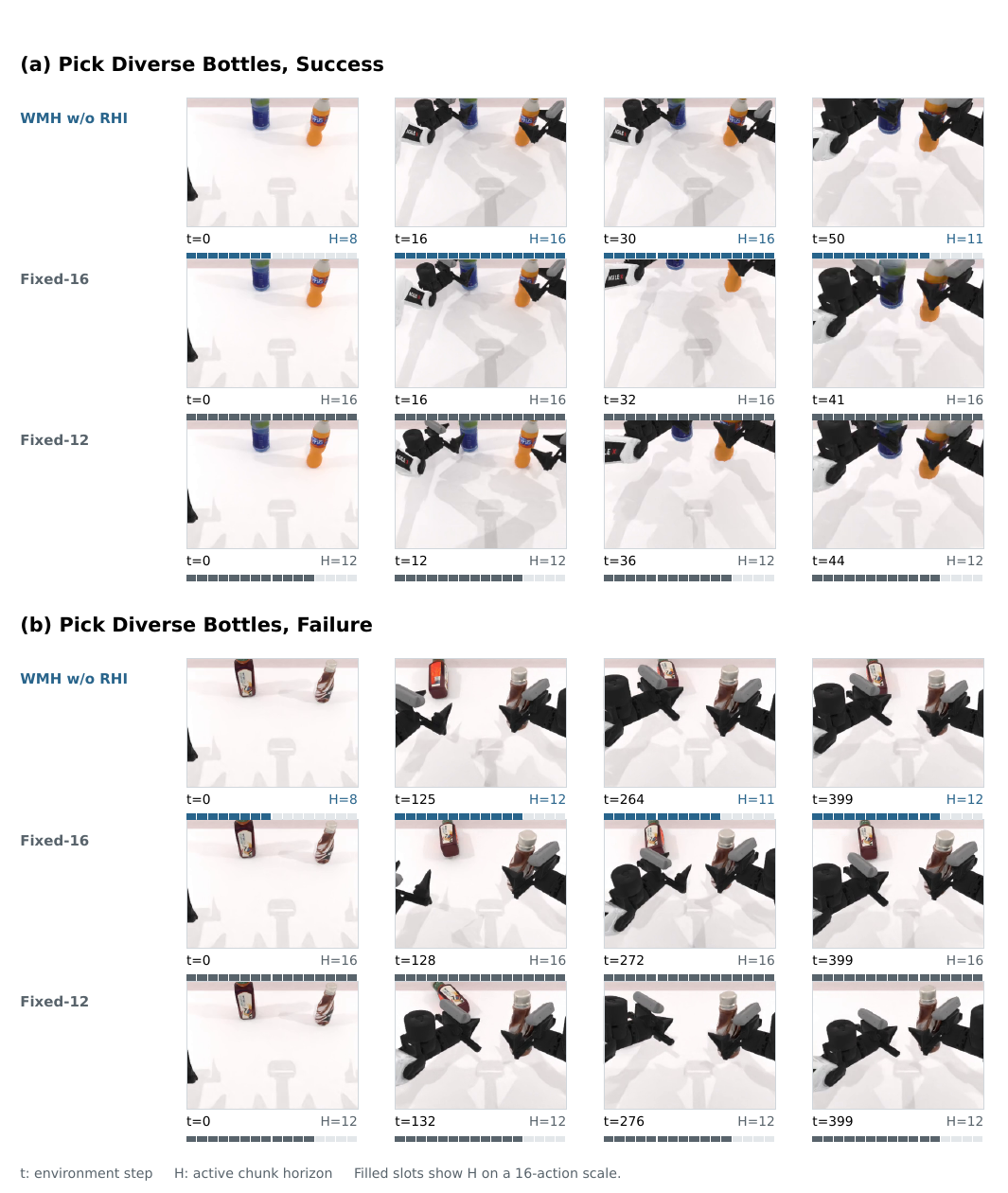}
\caption{Pick Diverse Bottles. Successful trajectories appear above failed trajectories. Rows compare WMH w/o RHI, Fixed-16, and Fixed-12 using four frames per trajectory. Frame labels give environment timesteps and active chunk horizons, with filled slots indicating horizon length on a 16-action scale.}
\label{fig:app_simulation_comparison}
\end{figure*}

\clearpage

\clearpage

\end{document}